\documentclass[10pt,twocolumn,letterpaper]{article}

\usepackage[pagenumbers]{cvpr}      

\usepackage{afterpage}
\usepackage{cuted}
\usepackage{stfloats}
\usepackage{multicol}
\usepackage{array}
\usepackage{multirow}
\usepackage{listings}
\usepackage{algorithm}
\usepackage{algpseudocode}
\usepackage[most]{tcolorbox}

\definecolor{codebg}{RGB}{247,248,250}
\definecolor{codeframe}{RGB}{210,214,220}
\definecolor{codegray}{RGB}{70,76,85}
\definecolor{codeaccent}{RGB}{31,86,132}
\definecolor{codevalue}{RGB}{34,105,74}
\definecolor{codekey}{RGB}{28,65,105}
\definecolor{codecomment}{RGB}{95,99,105}
\lstdefinestyle{paper-code}{
  backgroundcolor=\color{codebg},
  frame=single,
  rulecolor=\color{codeframe},
  framerule=0.35pt,
  basicstyle=\ttfamily\scriptsize,
  columns=flexible,
  keepspaces=true,
  showstringspaces=false,
  stringstyle=\color{codeaccent},
  breaklines=true,
  breakatwhitespace=false,
  xleftmargin=4pt,
  xrightmargin=4pt,
  aboveskip=5pt,
  belowskip=5pt
}
\lstdefinestyle{paper-code-wide}{
  backgroundcolor=\color{codebg},
  frame=single,
  rulecolor=\color{codeframe},
  framerule=0.45pt,
  framesep=6pt,
  basicstyle=\ttfamily\small,
  columns=fullflexible,
  keepspaces=true,
  showstringspaces=false,
  stringstyle=\color{codeaccent},
  breaklines=true,
  breakatwhitespace=false,
  numbers=left,
  numberstyle=\tiny\color{codegray},
  numbersep=9pt,
  xleftmargin=0pt,
  xrightmargin=0pt,
  aboveskip=4pt,
  belowskip=4pt
}
\lstdefinelanguage{json}{
  morestring=[b]",
  morecomment=[l]{//},
  moredelim=[s][\color{codekey}\bfseries]{"}{"},
  literate=
    *{0}{{{\color{codevalue}0}}}{1}
     {1}{{{\color{codevalue}1}}}{1}
     {2}{{{\color{codevalue}2}}}{1}
     {3}{{{\color{codevalue}3}}}{1}
     {4}{{{\color{codevalue}4}}}{1}
     {5}{{{\color{codevalue}5}}}{1}
     {6}{{{\color{codevalue}6}}}{1}
     {7}{{{\color{codevalue}7}}}{1}
     {8}{{{\color{codevalue}8}}}{1}
     {9}{{{\color{codevalue}9}}}{1}
}
\newtcbox{\promptlabel}{nobeforeafter,on line,boxrule=0pt,boxsep=1pt,
  left=2pt,right=2pt,top=1pt,bottom=1pt,colback=codeframe!45,
  coltext=codegray,fontupper=\bfseries\sffamily\scriptsize}
\newtcolorbox{promptbox}[1]{enhanced,arc=2pt,boxrule=0.45pt,
  colback=codebg,colframe=codeframe,title={#1},fonttitle=\bfseries\sffamily\small,
  coltitle=codegray,attach boxed title to top left={yshift=-2mm,xshift=3mm},
  boxed title style={boxrule=0pt,arc=1pt,colback=codeframe!55},
  left=7pt,right=7pt,top=8pt,bottom=6pt}

\definecolor{cvprblue}{rgb}{0.21,0.49,0.74}
\usepackage[pagebackref,breaklinks,colorlinks,allcolors=cvprblue]{hyperref}

\def\confName{CVPR}
\def\confYear{2027}

\title{Situated Learning: Grounding Actions in Task Context}

\hypersetup{pdftitle={Situated Learning: Grounding Actions in Task Context},pdfauthor={Guochen Xu, Xuyuan Li, Yushen Huang, Sixuan Zhao, Qingqian Tu, Hongyu Li, Yangyi Zhang, Liang Liu, Yang Yang}}
\author{Guochen Xu$^{1,*}$ \quad Xuyuan Li$^{1,*}$ \quad Yushen Huang$^{1}$ \quad Sixuan Zhao$^{1}$\\
Qingqian Tu$^{2}$ \quad Hongyu Li$^{2}$ \quad Yangyi Zhang$^{2}$ \quad Liang Liu$^{2}$ \quad Yang Yang$^{1,\dagger}$\\
\normalsize $^{1}$Zhejiang University, China \qquad $^{2}$Jiayi Junao (Shanghai) Technology Co., Ltd., China\\
\small $^{*}$Equal contribution \qquad $^{\dagger}$Corresponding author\\
\small Project page: \url{https://guochen-xv.github.io/walle-demo/}}

\begin{document}
\maketitle
\begin{abstract}
Robot demonstrations encode actions together with the local goals, contact relations, and physical conditions that connect successive operations. Recovering this structure from continuous, multi-view recordings is difficult because decisive evidence is brief and demonstrations may follow different task paths. We introduce Situated Learning, a demonstration-driven framework that learns task structure to guide skill preparation and execution. From demonstrations without phase annotations, it constructs a Situation: a phase graph whose contracts link local goals and physical conditions to execution skills and demonstration-derived references. The learned structure organizes phase-conditioned vision-language-action (VLA) training and prepares target-relative control references for precise local operations. At deployment, a Situated Agent selects among demonstrated paths, invokes the assigned skills, and checks physical outcomes before advancing. Experiments on six RoboDojo tasks and six real-robot manipulation tasks demonstrate the effectiveness of the learned Situations in coordinating heterogeneous skills, improving mean task success over the strongest evaluated baselines by 12\% and 18\% in absolute terms, respectively.
\end{abstract}
    
\begin{figure*}[t]
    \centering
    \includegraphics[width=\textwidth]{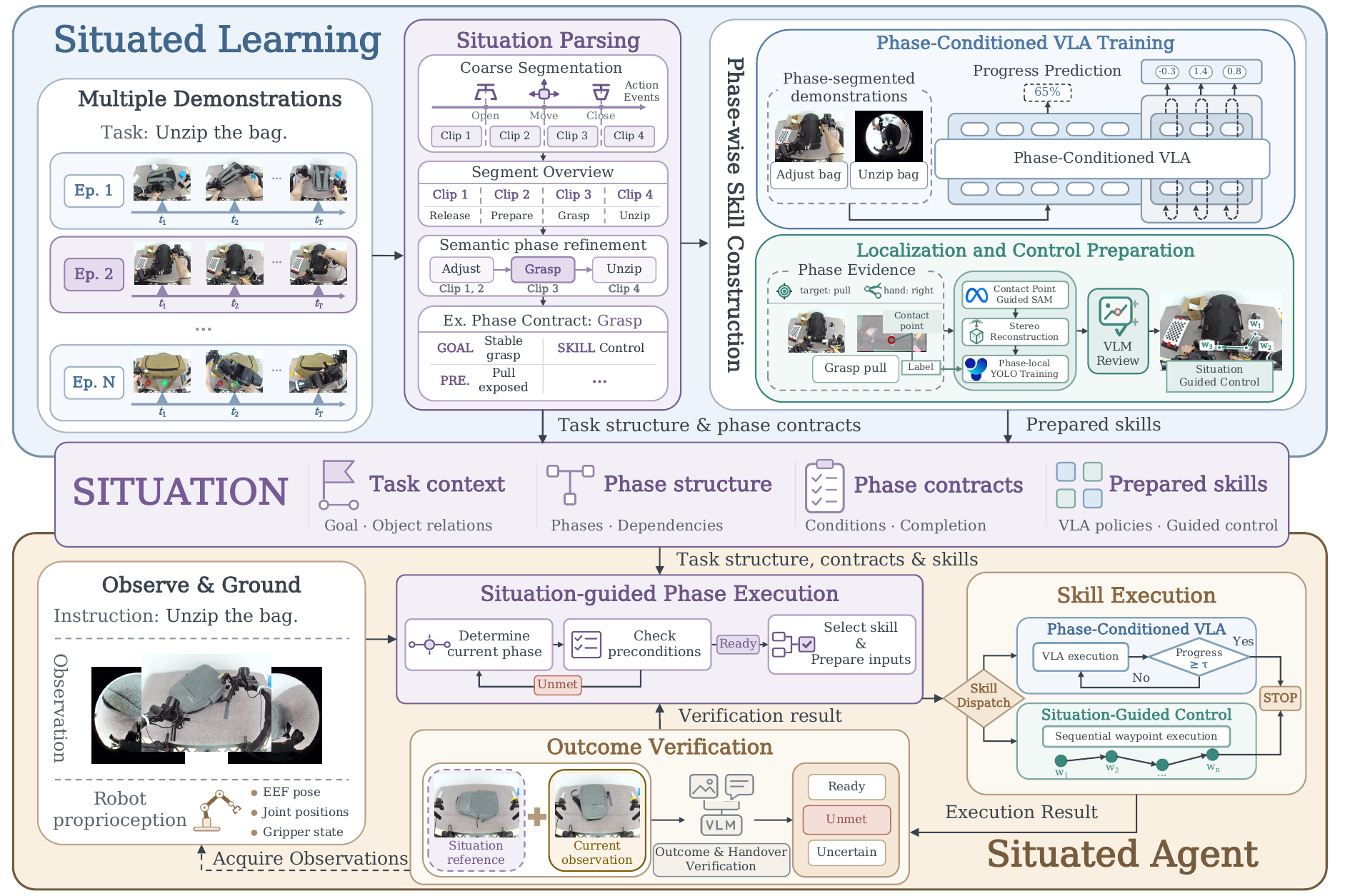}
    \caption{Overview of the proposed framework for situated learning in robotic manipulation. Demonstrations provide reusable phase knowledge comprising local goals, physical conditions, skill assignments, grasp references, and cross-phase dependencies for situation-guided execution. A phase-conditioned VLA is coordinated with local grasp control through outcome and handoff verification. Reviews during skill preparation are performed by VLMs; label acceptance additionally requires deterministic checks.}
    \label{fig:framework-overview}
\end{figure*}
\section{Introduction}
\label{sec:intro}

Robot demonstrations are a primary resource for learning manipulation skills. Recent vision-language-action (VLA) models leverage these trajectories to map observations and instructions to actions~\cite{brohan2023rt2,kim2024openvla,black2024pi0,openx2023,octo2024}. Our evaluation considers representative VLA systems, including $\pi_{0.5}$, DM0.5, G0.5, XR-1, and Hy-Embodied-0.5-VLA~\cite{black2025pi05,dm05,liu2026g05autoregressivestreamrobot,fan2026xr,zhang2026hy}. Complete task trajectories also encode the compositional structure of manipulation: which object parts must be contacted, how the arms coordinate, and what physical state one operation establishes for the next.

Consider a demonstration of \emph{unzip the bag}. Repositioning the deformable bag exposes the zipper pull, and acquiring the pull establishes the grasp needed for pulling. The relevant outcome is a confirmed hold on the pull, which motivates precise local control for acquisition and reactive visuo-motor policies for stabilizing or pulling the bag.

Prior work has studied temporal task structure and hierarchical skill organization from demonstrations~\cite{niekum2012learning,konidaris2012robot}, policy composition for temporally extended tasks~\cite{angelov2020composing}, and agent-level execution with reusable skills and feedback~\cite{fu2026capx,li2026spotter}. Recovering actionable structure from multimodal demonstrations requires relating continuous motions and gripper events to goal-directed phases, localizing decisive contact evidence across camera views and robot-state sequences, and aligning demonstrations that switch hands, skip satisfied steps, or follow alternative valid paths. These challenges raise a central question: \emph{how can multimodal demonstrations without phase annotations be automatically converted into a unified task representation that both guides the preparation of heterogeneous execution skills offline and coordinates their transitions through physical-outcome checks at deployment?}

This question echoes a long-standing view in education research. Situated learning theory holds that knowledge acquired apart from the activity in which it is used tends to remain inert, and that learners become competent by understanding how each action serves the goals and conditions of an authentic practice~\cite{brown1989situated,lave1991situated}. Following this view, we introduce \emph{Situated Learning}, a demonstration-driven framework that constructs a task-specific execution representation called a \emph{Situation} (Fig.~\ref{fig:framework-overview}). A Situation organizes demonstrated task paths into a phase graph whose \emph{phase contracts} specify local goals, physical conditions and outcomes, assigned skills, and execution references. The framework uses a vision-language model (VLM) to interpret goal-directed operations from multimodal evidence and align compatible operations across demonstrations while preserving alternative observed paths. Given existing models, execution skills, and calibrated robot interfaces, the framework is designed to derive task-specific phases, conditions, skill assignments, and references without manual correction.

The learned structure guides phase-conditioned VLA training and the preparation of target-relative control references. At deployment, a \emph{Situated Agent} selects among demonstrated paths, invokes the assigned skills, and checks physical outcomes before advancing. This connects skill preparation and execution through the goals and conditions learned from demonstrations.

We evaluate whether demonstration-derived task structure and execution materials improve task completion across simulated and real-world manipulation, using RoboDojo~\cite{chen2026robodojo} and real-robot tasks. Comparisons with standalone VLA policies and skill-orchestration baselines show improved overall success, while a Situation-context ablation examines the value of executable phase materials. Failure analysis further identifies the limits imposed by the available execution skills.

\paragraph{Contributions.}
Our main contributions are as follows:
\begin{itemize}
    \item We formulate the \emph{Situation}, a demonstration-grounded task representation that unifies phase goals, physical entry and handover conditions, heterogeneous skill assignments, and execution references for both offline skill preparation and runtime coordination.
    \item We propose an automated construction pipeline combining event-guided VLM interpretation and cross-demonstration alignment to build phase graphs from demonstrations without phase annotations and extract phase-segmented policy data, contact targets, and target-relative motion references.
    \item We show that using demonstration-derived task knowledge to prepare and coordinate skills improves overall task completion. Comparisons with VLA and agent baselines and a semantic-context ablation support the value of executable Situation materials and physical-outcome checks.
\end{itemize}

\section{Related Work}
\label{sec:related}

\subsection{Learning actions from demonstrations}
VLA models use robot trajectories to connect visual and language representations with action generation, spanning web-to-robot transfer, open-source generalist policies, flow-based action generation, and cross-robot training~\cite{brohan2023rt2,kim2024openvla,black2024pi0,openx2023,octo2024}. Our policy baselines span $\pi_{0.5}$~\cite{black2025pi05}, DM0.5~\cite{dm05}, G0.5~\cite{liu2026g05autoregressivestreamrobot}, XR-1~\cite{fan2026xr}, and Hy-Embodied-0.5-VLA~\cite{zhang2026hy}. These approaches also learn broad visuomotor behavior: G0.5, for example, interleaves task decomposition, grounding, and action generation in a shared autoregressive stream. Beyond VLA models, demonstration-trained visuomotor policies include action-chunking methods such as Action Chunking with Transformers and trajectory-generation methods such as Diffusion Policy~\cite{zhao2023act,chi2023diffusion}. VLM-guided manipulation further uses executable programs, 3D value or constraint maps, and point-based affordances to connect language reasoning with geometric control~\cite{liang2023codepolicies,huang2023voxposer,huang2024rekep,fang2024moka}. Our focus is complementary to policy architecture and pretraining: we derive execution references and their phase conditions from demonstrations.

\subsection{Recovering task structure from demonstrations}
Learning reusable skills and task structure from unstructured demonstrations has a long history~\cite{niekum2012learning,konidaris2012robot}; related work has also studied the composition of diverse policies for temporally extended tasks~\cite{angelov2020composing}. Single-demonstration methods retrieve and align demonstrated interactions~\cite{johns2021coarse,dipalo2024dinobot}, while waypoint extraction and language-action hierarchies provide compact intermediate control representations~\cite{shi2023awe,belkhale2024rth}. Our setting couples this structural inference to the interpretation of contact-rich, multimodal recordings and the preparation of heterogeneous execution skills. A phase identifies a goal-directed operation, preserves its source evidence, and specifies the physical relations needed at entry and handover. Event-guided visual interpretation and cross-demonstration alignment produce this representation, while skill preparation binds it to VLA data or checked grasp-control materials.

\subsection{Skill composition and execution feedback}
The execution baselines address complementary aspects of using robot capabilities. SayCan grounds language-level skill selection in robot affordances, while Inner Monologue uses environment feedback to update embodied plans~\cite{ahn2022saycan,huang2022innermonologue}; VLM-based evaluators also estimate value or task success from visual observations~\cite{ma2024gvl,du2023successvqa}. Recent embodied-agent systems study tool-aligned execution and harnesses around frozen robot policies~\cite{wang2026thea,lei2026toolaligned,huang2026roboharness}, while AGM emphasizes achievement-grounded memory for closed-loop progress tracking~\cite{gao2026agm}. CaP-X studies code-based manipulation and reusable skill synthesis~\cite{fu2026capx}; Harness VLA composes frozen VLA policies with analytic primitives, using task-specific traces and general rules acquired during exploration~\cite{zhang2026harnessvla}. PyRUA-Lean moves dependent operations, local checks, and retries into executable Python cells and selectively returns observations to reduce model-interaction overhead~\cite{si2026fewer}. Spotter keeps a frozen embodied policy in control during routine execution, screens its behavior in parallel, and invokes visual judgment and primitive-based repair when needed~\cite{li2026spotter}.

These methods already exploit feedback, reusable experience, or both; Spotter also evaluates an in-context demonstration setting. Situated Learning derives goal-directed phases and physical conditions from supplied multimodal demonstrations, then uses the same representation to prepare and coordinate learned and geometric skills. The execution comparisons evaluate the usefulness of this shared task representation for contact-rich manipulation.

\section{Situated Learning}
\label{sec:method}

\begin{figure*}[!t]
    \centering
    \includegraphics[width=0.78\textwidth]{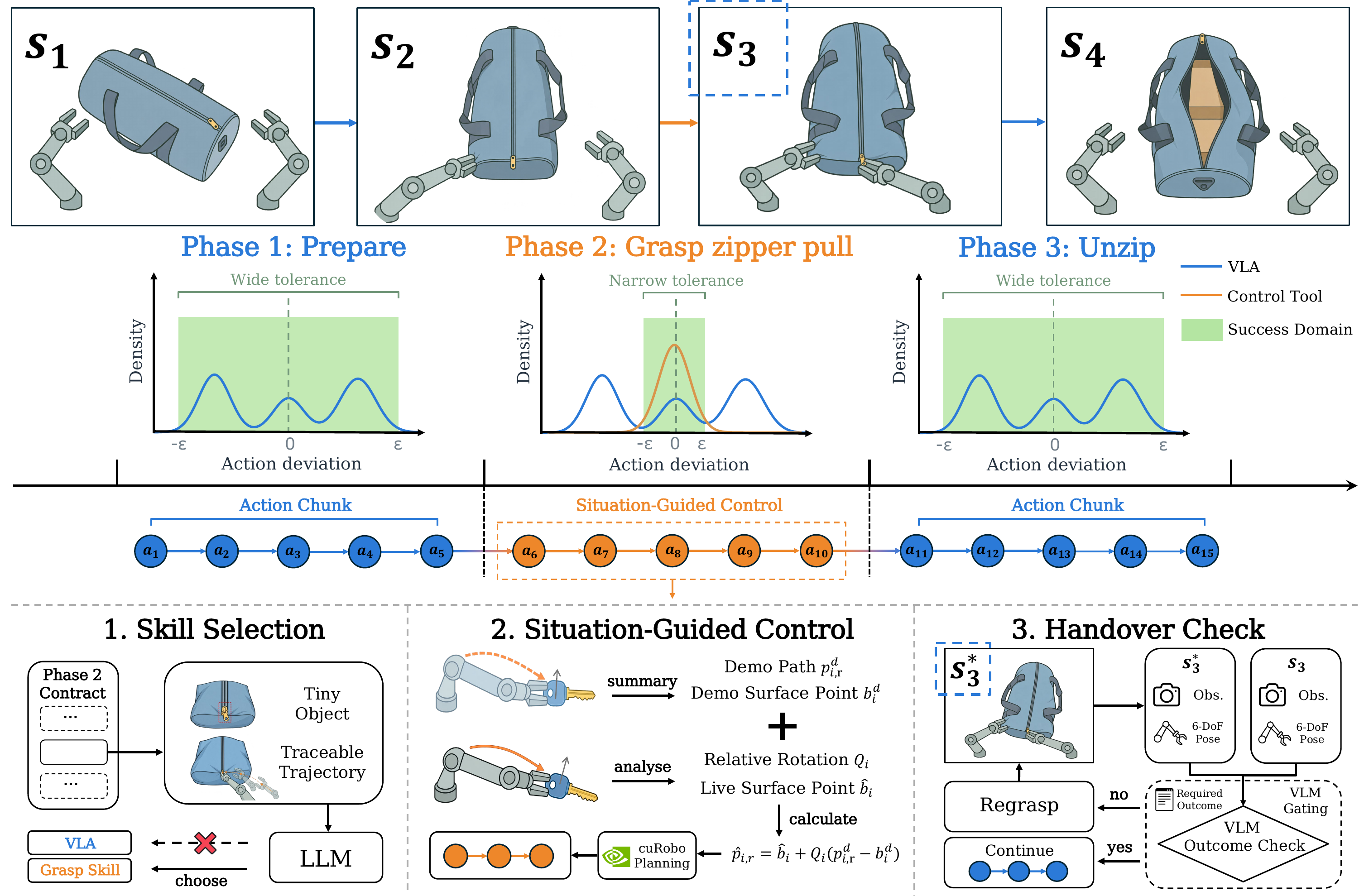}
\caption{Schematic skill coordination for unzipping a bag. The upper panels show that simple actions tolerate larger deviations and can succeed under VLA action distributions, whereas fine-grained actions require higher precision and therefore call for control strategies to improve execution reliability. The lower panels show skill selection, situation-guided trajectory transfer, and outcome-gated handover.}
    \label{fig:execution-pipeline}
\end{figure*}

\subsection{Problem Setup and Representation}
\label{sec:method-overview}

Given a task instruction $\ell$ and unlabeled demonstrations $\mathcal D=\{\tau^{(n)}\}_{n=1}^{N}$ containing synchronized multi-view observations, robot states, and actions, we construct a task representation for skill preparation and execution. Vision-language and perception models, execution capabilities, and calibrated robot interfaces are given; task structure and execution references are derived from demonstrations.

\noindent\textbf{Situation.} A \emph{Situation} is a task-specific directed graph of phases, where each phase is an operation with a local goal and each edge is an observed transition (Fig.~\ref{fig:framework-overview}). It retains demonstrated paths and their source references for skill preparation and execution.

\noindent\textbf{Phase contract.} Each phase is described by
\begin{equation}
    \sigma_i=(g_i,\mathrm{Pre}_i,\mathrm{Eff}_i,\mathrm{Hand}_i,\kappa_i,\mathcal R_i).
    \label{eq:phase}
\end{equation}
Here, $g_i$ specifies the goal, target, acting arms, and instruction $\ell_i$; $\mathrm{Pre}_i$, $\mathrm{Eff}_i$, and $\mathrm{Hand}_i$ specify entry conditions, intended outcomes, and handover requirements. Conditions shared across phases encode physical dependencies. The skill $\kappa_i$ is a VLA policy, a situation-guided controller, or a Home or Hold operation. References $\mathcal R_i$ link source intervals and visual evidence to VLA training segments or controller localization and trajectory references.

\subsection{Phase Graph Construction}
\label{sec:method-construction}

We construct the phase graph by identifying goal-directed operations within demonstrations and consolidating compatible operations across them. Gripper transitions, arm motions, and recorded returns provide candidate temporal boundaries. For each event-sequence group, a VLM analyzes representative demonstrations in two passes: an overview establishes the task context, while detailed main-camera and wrist observations resolve operation goals, acting arms, and contact relations. This analysis groups adjacent segments into phases, retaining recorded Home and Hold operations as separate control stages.

Across sequences, phase summaries are aligned by their role in task progression, while source order and occurrence-specific references are preserved. Gaps are retained for omitted steps. Corresponding goals may nevertheless be achieved through different manipulation methods. We therefore compare aligned operation segments visually and assign shared phase identities to those with compatible execution methods. The directed graph is then formed by connecting phases in their demonstrated order. Each source path retains its original frame intervals and visual references.

Where demonstrated paths diverge, we infer branch-selection conditions from their entry observations. The VLM compares target-relative position, orientation, and accessibility to characterize when each alternative can begin. These conditions annotate the corresponding outgoing transitions, while unresolved conditions remain unspecified. The resulting graph links shared operations to demonstrated routes and visual entry conditions, providing the structure for skill preparation and online path selection. Intended phase outcomes are retained for verification during execution.

\subsection{Skill Preparation}
\label{sec:method-skills}

The phase graph specifies the task's operations and their order; skill preparation determines how each operation is executed. An LLM proposes a skill assignment from the phase goal, contact target, and demonstrated motion evidence. We then prepare either phase-conditioned training data for a VLA or task-specific references for the existing situation-guided controller. In the bag-unzipping example of Fig.~\ref{fig:execution-pipeline}, these routes support VLA-based preparation and pulling, with situation-guided control for acquiring the zipper pull.

\paragraph{VLA preparation.}
For VLA-assigned phases, we pair the corresponding demonstration segments with phase-specific instructions for policy training. This representation is compatible with different demonstration-trained executors, including action-chunking and trajectory-generation policies~\cite{zhao2023act,chi2023diffusion}. Each phase occurrence in episode $n$ has an interval $[s_i^{(n)},e_i^{(n)}]$. These boundaries provide a phase identifier $z_t^{(n)}=i$ and a normalized within-phase progress target
\begin{equation}
    \rho_t^{(n)}=\operatorname{clip}\!\left(
        \frac{t-s_i^{(n)}}{e_i^{(n)}-s_i^{(n)}},0,1\right),
    \qquad s_i^{(n)}\leq t\leq e_i^{(n)}.
    \label{eq:phase-progress-target}
\end{equation}
The phase identifier selects the instruction $\ell_i$, while $\rho_t^{(n)}$ supervises a progress head $\widehat\rho_t=h_\psi(\xi_t,\ell_i)$ operating on policy features $\xi_t$. The head is trained alongside the action objective with a weighted soft-target loss on $[0,1]$. Unlike VLM value or success estimators~\cite{ma2024gvl,du2023successvqa}, its prediction supplies a phase-boundary timing cue rather than a physical-success judgment (Sec.~\ref{sec:method-execution}).

\paragraph{Control preparation.}
For phases considered for situation-guided control, we extract target-localization references and target-relative end-effector trajectories from the demonstrations (Sec.~\ref{sec:method-grasp-handoff}). A control assignment is accepted only when these materials pass localization, geometry, calibration, and controller checks; grasp phases additionally require valid gripper-closure references. Otherwise, the phase is assigned to the VLA and the rejection reason is retained. Recorded Home and Hold stages use their corresponding robot operations. The finalized assignments and materials are packaged with the phase graph and contracts as a Situation.

\begin{figure*}[t]
\centering
\begingroup
\setlength{\fboxsep}{0pt}
\setlength{\fboxrule}{0.3pt}
\newcommand{\demoframe}[2]{%
  \begin{minipage}[t]{0.19\linewidth}
    \centering
    \fcolorbox{black!25}{black!4}{%
      \parbox[c][0.70\linewidth][c]{\dimexpr\linewidth-2\fboxrule\relax}{%
        \centering
        \IfFileExists{#1}{%
          \includegraphics[width=\linewidth,height=0.70\linewidth,keepaspectratio]{#1}%
        }{%
          {\small\color{black!50}Demonstration frame\\[3pt]Image pending}%
        }%
      }%
    }\\[2pt]
    {\small #2}
  \end{minipage}%
}

\demoframe{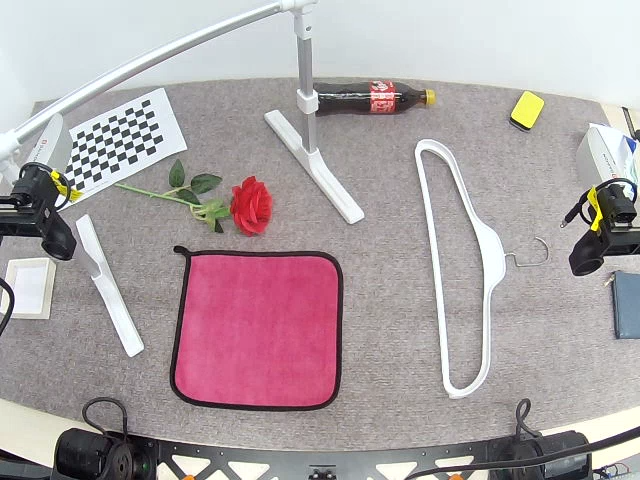}{Phase 1}\hfill
\demoframe{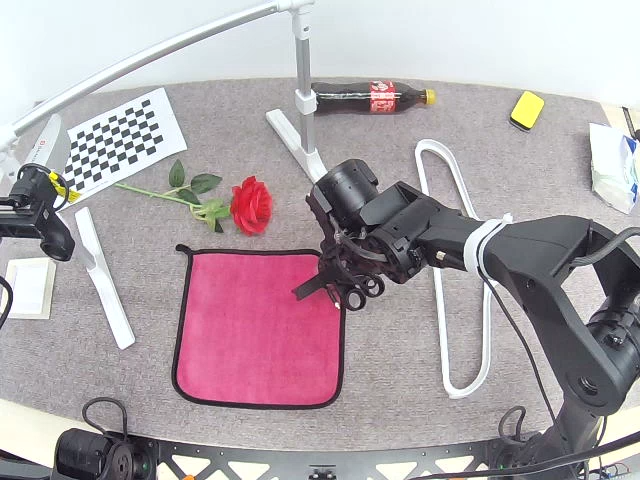}{Phase 2}\hfill
\demoframe{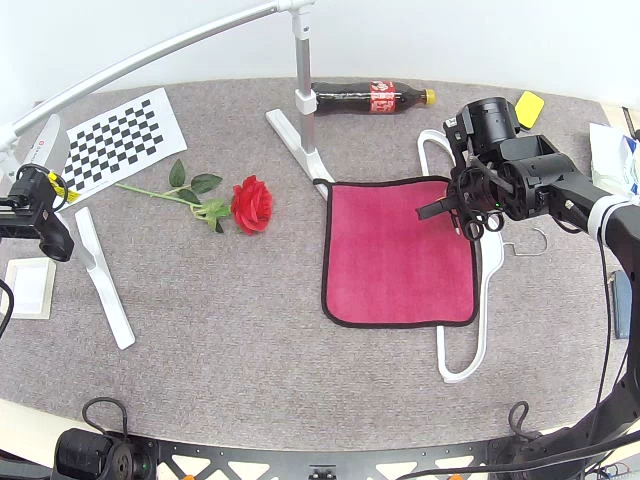}{Phase 3}\hfill
\demoframe{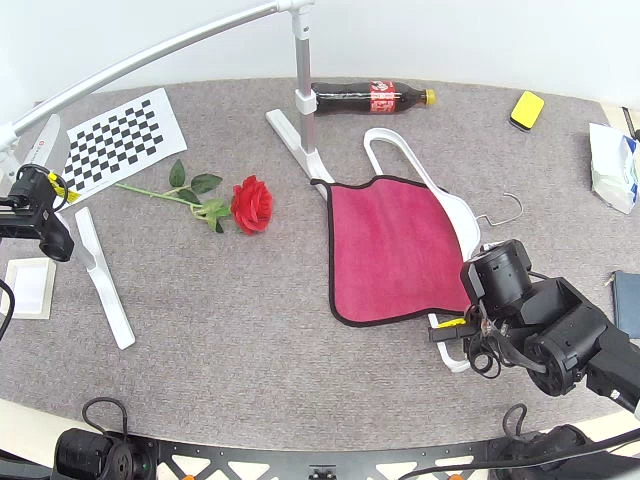}{Phase 4}\hfill
\demoframe{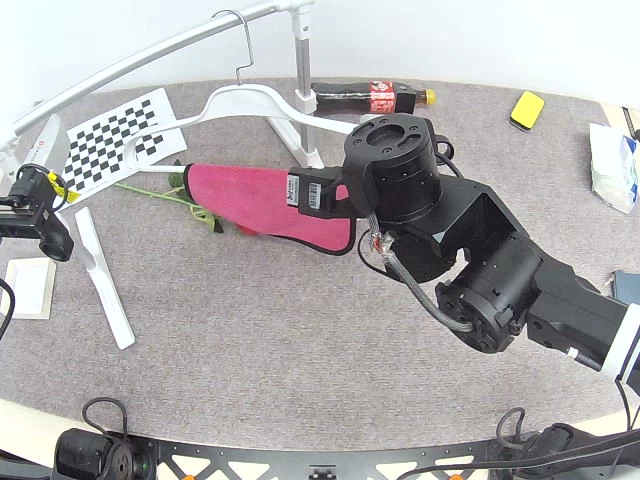}{Phase 5}
\par\vspace{3pt}
\begin{minipage}{\linewidth}
\small
\textbf{(a) Dishcloth hanging:} ``Hang up the dishcloth.''

\end{minipage}
\par\vspace{8pt}

\demoframe{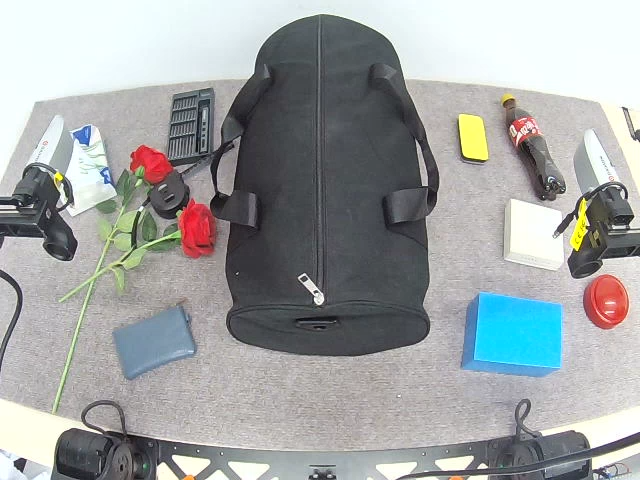}{Phase 1}\hfill
\demoframe{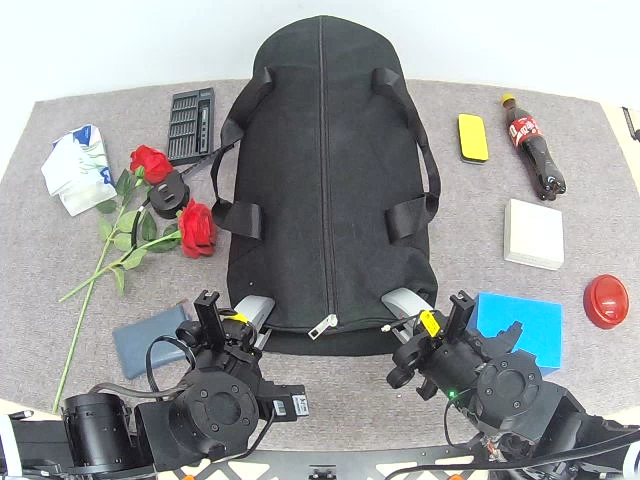}{Phase 2}\hfill
\demoframe{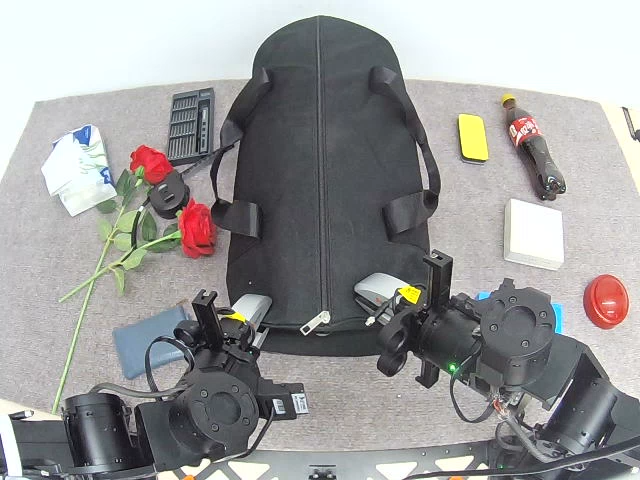}{Phase 3}\hfill
\demoframe{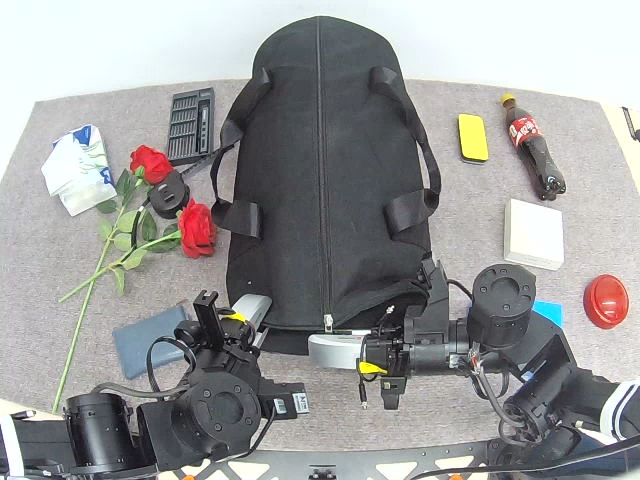}{Phase 4}\hfill
\demoframe{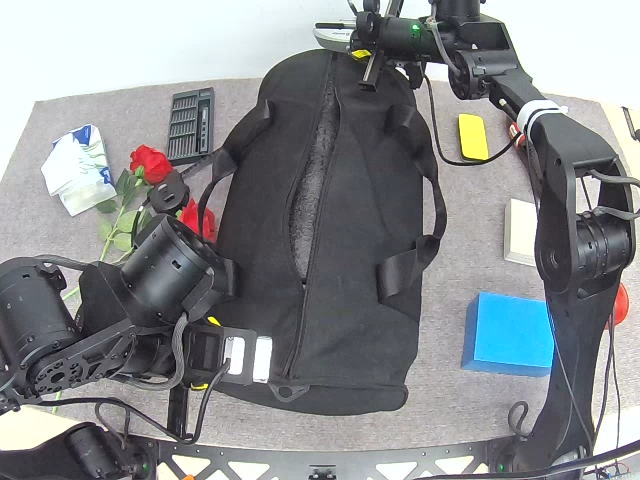}{Phase 5}
\par\vspace{3pt}
\begin{minipage}{\linewidth}
\small
\textbf{(b) Handbag zipper:} ``Unzip the bag.''
\end{minipage}
\par\vspace{8pt}

\demoframe{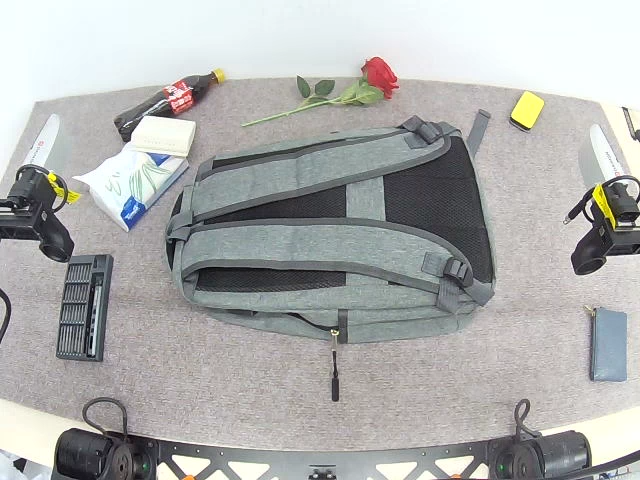}{Phase 1}\hfill
\demoframe{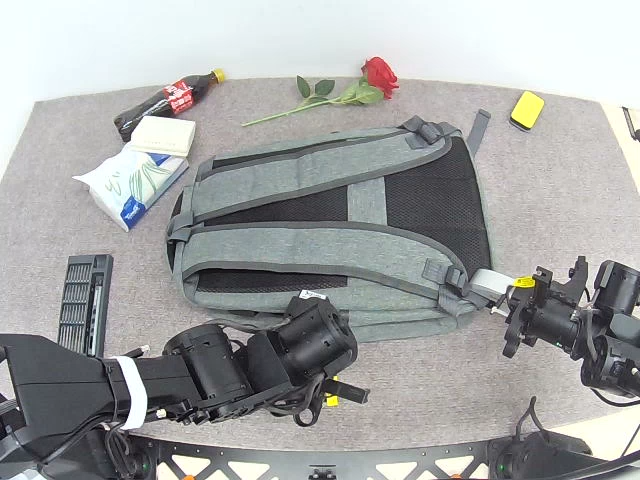}{Phase 2}\hfill
\demoframe{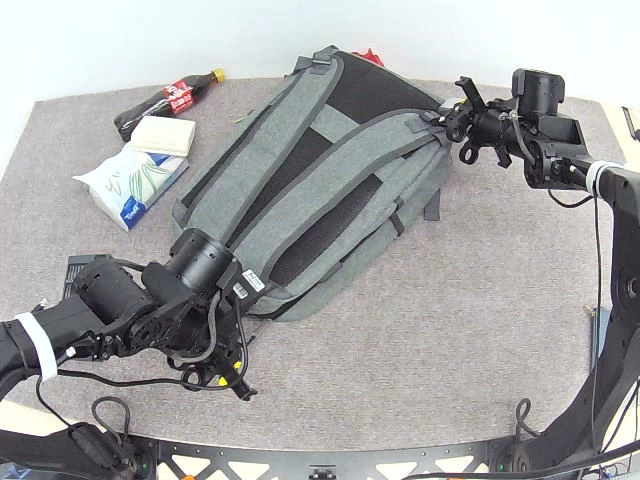}{Phase 3}\hfill
\demoframe{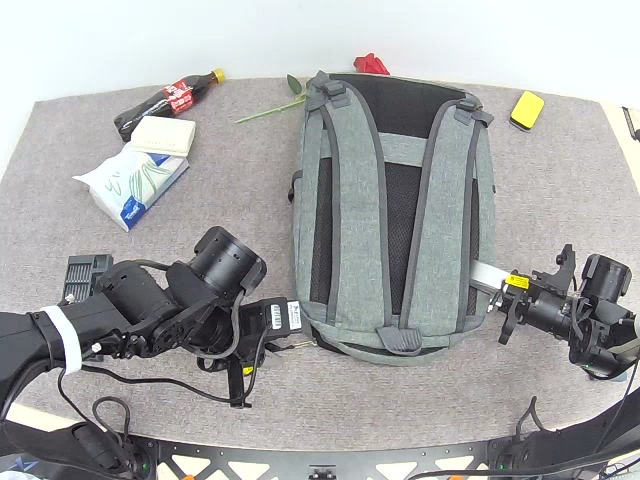}{Phase 4}\hfill
\demoframe{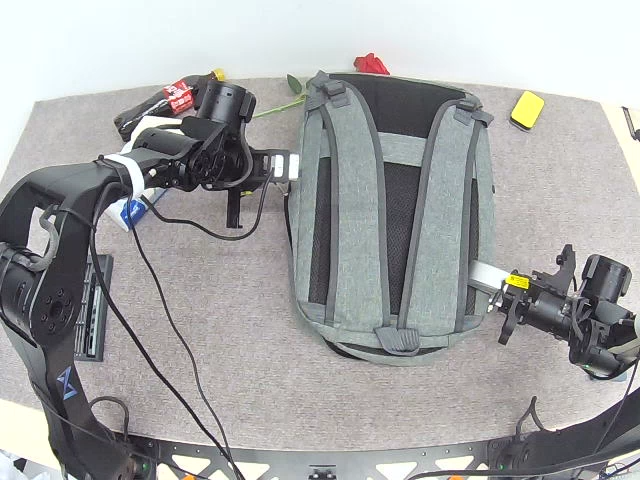}{Phase 5}
\par\vspace{3pt}
\begin{minipage}{\linewidth}
\small
\textbf{(c) Backpack zipper:} ``Grasp the zipper pull and unzip the backpack.''
\end{minipage}
\endgroup
\caption{Overview of three Real-robot task and five-stage demonstration sequences
for dishcloth hanging, handbag unzipping, and backpack unzipping. The stages
are ordered from left to right, with the task instruction below
each sequence.}
\label{fig:real-robot-demos}
\end{figure*}

\subsection{Situation-Guided Control}
\label{sec:method-grasp-handoff}

The situation-guided controller executes a phase by transferring its demonstrated end-effector trajectory to the observed target (bottom-center panel of Fig.~\ref{fig:execution-pipeline}). This target-relative transfer is related to single-demonstration retrieval and alignment methods such as DINOBot~\cite{dipalo2024dinobot}, but here it is conditioned on a demonstration-derived phase contract and calibrated metric anchor.

The control reference pairs the demonstrated contact target with a trajectory expressed relative to that target. For grasp phases, SAM~\cite{kirillov2023sam} provides point- or box-prompted masks, while SAM 3~\cite{carion2026sam} supports concept-conditioned candidate generation; calibrated stereo reconstruction then establishes a metric surface anchor. The reference retains the end-effector poses, gripper events, and terminal hold. At execution time, fresh target localization supplies the live anchor and orientation needed to align the reference. Localization preparation and reference-validation details are given in Appendix.

For phase $i$, let $b_i^d$ and $\widehat{b}_i$ be the demonstrated and live target surface anchors in the robot-base frame. Let $p_{i,r}^d$ and $R_{i,r}^d$ denote the demonstrated tool-center-point (TCP) position and orientation at reference index $r$. We estimate target principal axes from the demonstration mask and the live mask-supported stereo point cloud, transform them to the robot-base frame, and resolve their $180^\circ$ sign ambiguity. Their unit projections onto the plane with estimated unit surface normal $n_i$ are denoted by $a_i^d$ and $\widehat{a}_i$. The signed alignment angle and rotation are
\begin{equation}
    \begin{aligned}
        \delta_i
        &= \operatorname{atan2}\!\left(
        n_i^{\top}(a_i^d\!\times\!\widehat{a}_i),
        (a_i^d)^{\top}\widehat{a}_i\right),\\[-1pt]
        Q_i &= \operatorname{Rot}(n_i,\delta_i).
    \end{aligned}
    \label{eq:axis-rotation}
\end{equation}
The transferred TCP poses are
\begin{equation}
    \begin{aligned}
        \widehat{p}_{i,r}
        &= \widehat{b}_i
        + Q_i\!\left(p^d_{i,r}-b^d_i\right),\\[-1pt]
        \widehat{R}_{i,r}
        &= Q_iR^d_{i,r}.
    \end{aligned}
    \label{eq:reference-transfer}
\end{equation}
Thus, the same rotation aligns the target-relative position offsets and TCP orientations, while the live anchor determines their translation.

The transferred TCP poses are mapped to the robot link frame using the calibrated tool offset and passed to the existing cuRobo planner~\cite{sundaralingam2023curobo}. Before dispatch, the robot adapter checks joint limits, start-state consistency, velocity and acceleration bounds, trajectory validity, and collisions.

\subsection{Situated Agent}
\label{sec:method-execution}

The Situated Agent tracks the active phase and condition history and invokes the assigned skill. At branches, it compares live observations with stored branch conditions and entry references to select among demonstrated paths.

Completion signals trigger review, not automatic advancement. When the progress head and boundary-hold runtime are available, a VLA phase pauses at $\widehat\rho_t\geq\tau$, holding the robot and discarding unexecuted actions. Control phases request review after motion completion. Following feedback-based execution~\cite{huang2022innermonologue,gao2026agm}, a VLM checks $\mathrm{Eff}_i$ and $\mathrm{Hand}_i$ using live images, up to three demonstration references, and a phase-specific question when available.

A positive review advances along the selected path; a negative review triggers a retry after restoring entry conditions. Reviews and retries are logged with their evidence and timing. Exhausting the retry budget or failing to restore entry conditions requires operator assistance, which is not used in evaluation rollouts.

\afterpage{\begin{table*}[!t]
\centering
\small
\setlength{\tabcolsep}{0.95pt}
\renewcommand{\arraystretch}{1.1}
\newcommand{\simresult}[2]{{\footnotesize #1 / #2}}
\newcommand{\alignedheader}[1]{\begin{tabular}[c]{@{}c@{}}#1\end{tabular}}
\begin{tabular*}{\textwidth}{@{\hspace{8pt}}l@{\extracolsep{\fill}}cccccccccc@{\hspace{8pt}}}
\toprule
& \multicolumn{5}{c}{VLA} & \multicolumn{5}{c}{Agent} \\
\cmidrule(lr){2-6}\cmidrule(lr){7-11}
\alignedheader{Task} & \alignedheader{$\pi_{0.5}$} & \alignedheader{G0.5} & \alignedheader{DM0.5} & \alignedheader{XR-1} & \alignedheader{Hy-VLA} & \alignedheader{CaP-X} & \alignedheader{Harness\\VLA} & \alignedheader{Spotter} & \alignedheader{PyRUA-\\Lean} & \alignedheader{SL(ours)} \\
\midrule
deposit\_coin & \simresult{0}{4.40} & \simresult{0}{0.40} & \simresult{0}{1.20} & \simresult{0}{4.80} & \simresult{0}{0.00} & \simresult{0}{3.60} & \simresult{0}{3.60} & \simresult{2}{6.80} & \simresult{10}{16.40} & \textbf{\simresult{32}{45.60}} \\
fold\_clothes & \simresult{44}{51.20} & \simresult{12}{19.20} & \simresult{20}{32.80} & \simresult{16}{24.00} & \simresult{4}{14.40} & \simresult{0}{10.40} & \simresult{36}{44.80} & \simresult{48}{53.60} & \simresult{36}{40.80} & \textbf{\simresult{64}{70.83}} \\
fold\_clothes\_random & \simresult{24}{32.00} & \simresult{0}{0.00} & \textbf{\simresult{36}{45.60}} & \simresult{0}{4.00} & \simresult{0}{1.60} & \simresult{0}{12.80} & \simresult{8}{20.00} & \simresult{28}{35.20} & \simresult{36}{40.80} & \simresult{36}{44.00} \\
insert\_key & \simresult{0}{7.20} & \simresult{0}{7.50} & \simresult{0}{7.80} & \simresult{0}{14.70} & \simresult{0}{0.00} & \simresult{0}{6.60} & \simresult{0}{1.50} & \simresult{0}{5.40} & \simresult{0}{12.90} & \textbf{\simresult{10}{22.00}} \\
plug\_in\_charger & \simresult{4}{4.00} & \simresult{0}{0.00} & \simresult{0}{0.00} & \simresult{0}{0.00} & \simresult{2}{2.00} & \simresult{0}{0.00} & \simresult{0}{0.00} & \simresult{2}{2.00} & \simresult{10}{10.00} & \textbf{\simresult{22}{22.00}} \\
sweep\_blocks & \simresult{0}{0.00} & \simresult{0}{0.00} & \textbf{\simresult{4}{4.00}} & \simresult{4}{4.00} & \simresult{0}{0.00} & \simresult{0}{0.00} & \simresult{0}{0.00} & \simresult{0}{0.00} & \simresult{0}{0.00} & \simresult{0}{0.00} \\
\bottomrule
\end{tabular*}
\caption{Simulation results on six selected RoboDojo tasks. Each cell reports success rate (\%) / official RoboDojo evaluator score. Both groups use a single evaluation seed with identical per-task episode counts. Cross-task summaries use the unweighted mean of task success rates. SL denotes Situated Learning.}
\label{tab:sim-comparison}
\end{table*}

\begin{table*}[t]
\centering
\small
\setlength{\tabcolsep}{3pt}
\renewcommand{\arraystretch}{1.18}
\newcommand{\realheader}[1]{\makebox[0.088\textwidth][c]{\begin{tabular}[c]{@{}c@{}}#1\end{tabular}}}
\begin{tabular*}{\textwidth}{@{\hspace{8pt}}p{0.26\textwidth}@{\extracolsep{\fill}}ccc@{\hspace{12pt}}cccc@{\hspace{8pt}}}
\toprule
\multirow[c]{2}{*}[-0.85\baselineskip]{Task} & \multicolumn{3}{c}{VLA} & \multicolumn{4}{c}{Agent} \\
\cmidrule(lr){2-4}\cmidrule(lr){5-8}
& \realheader{$\pi_{0.5}$} & \realheader{G0.5} & \realheader{DM0.5} & \realheader{Harness\\VLA} & \realheader{Spotter} & \realheader{PyRUA-\\Lean} & \realheader{\textbf{SL}\\(ours)} \\
\midrule
Backpack zipper & 46 & 0 & 46 & 0 & 0 & 0 & \textbf{52} \\
Wallet zipper & 10 & 0 & 2 & 0 & 0 & 0 & \textbf{24} \\
Dishcloth hanging & 62 & 0 & 12 & 0 & 0 & 0 & \textbf{76} \\
Buckle release & 0 & 0 & 0 & 0 & 0 & 0 & \textbf{14} \\
Drawstring slider & 26 & 0 & 6 & 0 & 0 & 0 & \textbf{46} \\
Handbag zipper & 24 & 0 & 0 & 0 & 0 & 0 & \textbf{64} \\
\midrule
Mean & 28 & 0 & 11 & 0 & 0 & 0 & \textbf{46} \\
\bottomrule
\end{tabular*}
\caption{Real-robot success rates (\%) on six tasks. Mean is the unweighted task average. Each VLA and Situated Learning is evaluated on 50 episodes per task under task-specific time limits, and each agent on 10 episodes per task with at most 20 API calls per episode.}
\label{tab:real-comparison}
\end{table*}
}

\section{WALLE Platform}
\label{sec:walle}

We implement and evaluate our system within WALLE, an integrated platform for embodied-AI experiments. WALLE combines real-robot data collection, simulation, dataset management, model training, deployment, and evaluation under a shared experiment lifecycle. It provides common observation and action interfaces across real and simulated workspaces while keeping model runtimes and execution processes isolated.

In this work, Situated Learning is implemented as a WALLE learning workload. It consumes demonstration datasets and produces versioned Situation artifacts containing phase contracts, references, and executable skill materials. These artifacts are then passed to the deployment and evaluation workflows, allowing the same learned representation to be tested on the robot or in simulation. WALLE serves as the experimental substrate; the learning procedure itself is described in Sec.~\ref{sec:method}. Further platform architecture and implementation details are provided in the supplementary material.

\section{Experiments}
\label{sec:experiments}

We organize the evaluation around three questions. First, we compare task execution on six selected RoboDojo tasks using Situated Learning and the listed VLA and agent baselines. Second, we compare end-to-end execution on six real-robot tasks under fixed prompts, time limits, and no intervention. Third, we isolate the contribution of executable Situation materials in a dishcloth-hanging ablation. Section~\ref{sec:failure-analysis} then analyzes failure cases that expose the limits of the current skill set.

\subsection{Evaluation Protocol}
\label{sec:setup}

The real-robot task definitions and demonstration sequences are shown in Fig.~\ref{fig:real-robot-demos}. We evaluate the same task instruction for all methods within a task. For each real-robot task, the deployed Situation is generated automatically from demonstrations; operators select its deployment version without editing its phases, conditions, skill assignments, or execution references. After an episode starts, no method receives human intervention; timeouts and API-budget exhaustion terminate the episode under the rules below.

\paragraph{Hardware and sensing.} Simulation uses the dual-arm ARX X5; real-robot experiments use the IMetaY1 bimanual platform with coupled grippers, operated at 30~Hz. A head-mounted RealSense D435i provides stereo observations for environment-side localization.

\paragraph{Simulation benchmark.} We implement our RoboDojo~\cite{chen2026robodojo} simulation evaluation pipeline by adapting the evaluation logic of XPolicyLab~\cite{community2026xpolicylab}. We select six entries that expose alignment, insertion, deformable-object manipulation, tool use, and bimanual coordination while matching our focus on task organization and action execution. RoboDojo also contains tasks whose dominant challenge is semantic interpretation or open-ended instruction grounding; these are outside the current framework because its Situation representation assumes phase-local action capabilities and explicit physical handoff conditions. Folding and sweeping variants are treated as separate tasks. Coin deposit, key insertion, and charger insertion use 50 episodes per seed; standard folding, randomized folding, and sweeping use 25, for 225 episodes per method. VLA and agent baselines use one seed and the same allocation. We use RoboDojo v0.2.0 with Isaac Sim 5.1 and Isaac Lab 2.3; observations contain one head view, two $640\times480$ wrist views, joint states, and end-effector states.

\paragraph{Real-robot benchmark.} The benchmark contains six fine-manipulation tasks: backpack zipper, wallet zipper, handbag zipper, drawstring slider, buckle release, and dishcloth hanging. Episodes start from the same robot pose and physical objects, with operator-varied placement; success criteria are in the supplement.

\subsection{Baselines, Training, and Metrics}
\label{sec:baselines}

We compare policy-level and agent-level systems. VLA baselines map visual observations and the task instruction to actions, whereas agents additionally select, sequence, or invoke execution skills. All agents and Situated Learning use gpt-6.1-sol and receive the same task prompt within a task.

\paragraph{Baselines.} The simulation VLA baselines are $\pi_{0.5}$~\cite{black2025pi05}, DM0.5~\cite{dm05}, G0.5~\cite{liu2026g05autoregressivestreamrobot}, XR-1~\cite{fan2026xr}, and Hy-Embodied-0.5-VLA~\cite{zhang2026hy}. The real-robot VLA baselines are $\pi_{0.5}$, DM0.5, and G0.5. The simulation agent baselines are CaP-X~\cite{fu2026capx}, Harness VLA~\cite{zhang2026harnessvla}, PyRUA-Lean~\cite{si2026fewer}, and Spotter~\cite{li2026spotter}; the real-robot agent baselines are Harness VLA, PyRUA-Lean, and Spotter. Situated Learning uses $\pi_{0.5}$ as its VLA component, with the corresponding task-specific trained checkpoint. Harness VLA and Spotter use the same checkpoint as their VLA tool. For the real-robot benchmark, each VLA baseline and Situated Learning is evaluated 50 times per task, while each agent baseline is evaluated 10 times per task with at most 20 API calls per episode.

\paragraph{Training and normalization.} The simulation evaluation covers the six RoboDojo task entries listed in Table~\ref{tab:sim-comparison}. The VLA models share normalization statistics computed from 800 training demonstrations (100 per task across eight training tasks); the randomized folding and sweeping variants are absent from training. Real-robot policies use task-specific local demonstrations, checkpoints, and normalization statistics. Training-set sizes are in the supplement.

\paragraph{Metrics and budgets.} The primary metric is task success. Simulation also reports the official RoboDojo score (mean per-episode score on a 0--100 scale); real-robot success uses the operator-defined physical criterion. For progress-based VLA phase termination, we use $\widehat\rho_t\geq\tau$ with $\tau=0.9$; crossing this threshold requests a boundary hold and outcome review. VLA time limits and the real-robot agent 20-call budget are fixed parts of the protocol.

\subsection{Comparative Results}
\label{sec:results}

Situated Learning achieves the highest observed macro-average success rate among the evaluated VLA and agent methods in both simulation and real-robot experiments (Tables~\ref{tab:sim-comparison} and~\ref{tab:real-comparison}).

\paragraph{Simulation: end-to-end execution.} Table~\ref{tab:sim-comparison} reports complete results for all six tasks. Situated Learning achieves a 27.3\% unweighted macro-average success rate, compared with 15.3\% for PyRUA-Lean, the strongest evaluated baseline by this metric. It has the highest observed success rate on coin deposit (32\%), standard folding (64\%), key insertion (10\%), and charger insertion (22\%). On randomized folding, it matches DM0.5 and PyRUA-Lean at 36\%. Sweeping remains unsuccessful at 0/0.00; the corresponding skill limitation is analyzed in Sec.~\ref{sec:failure-analysis}. The single-seed results are descriptive comparisons of the observed success rates.

\paragraph{Real robot: end-to-end execution.} Table~\ref{tab:real-comparison} shows that Situated Learning has the highest observed success rate on all six tasks and reaches a 46\% unweighted macro-average, compared with 28\% for $\pi_{0.5}$ and 11\% for DM0.5. The largest absolute margins occur on handbag zippers (+40\%) and the drawstring slider (+20\%), where phase organization and contact-specific execution provide the most room for improvement. The remaining tasks show the same direction of improvement but also expose the residual bottleneck: wallet zippers and buckle release remain below 25\% success even with Situation-guided execution. The three agent baselines complete no episode in this benchmark; because VLA/SL and agent methods use 50 and 10 episodes per task, respectively, this cross-group comparison should be read as a descriptive point-estimate comparison.

\subsection{Ablation Study}
\label{sec:ablations}

This ablation isolates executable Situation materials. On dishcloth hanging,
comparison agents receive the same operator-selected Situation context and task
instruction, while Situated Learning uses its own automatically constructed
Situation with executable materials. The comparison context contains no images,
trajectories, or control parameters. The four-stage score assigns 25 points per
stage, and each method is evaluated on 10 episodes.

Table~\ref{tab:real-ablations} shows that the three context-only agents complete no episode, although their stage scores (25--37.5) indicate partial staging. Situated Learning reaches 70\% success and a 92.5 stage score. In this task and protocol, semantic context alone is therefore insufficient for completion; the result isolates the contribution of executable phase-local skills and outcome checks.

\subsection{Failure Analysis and Limitations}
\label{sec:failure-analysis}

G0.5's failure across all real-robot tasks may be related to motion discontinuities observed when mapping its 60-dimensional action output to the robot's 14-dimensional control interface.

The sweeping row in Table~\ref{tab:sim-comparison} exposes a limitation of the current framework. Situated Learning obtains 0/0.00 on sweep\_blocks. This task contains phases that can only be assigned to the VLA in the current skill library, because no local controller or alternative execution primitive is available for the required sweeping behavior. When the underlying VLA cannot reliably execute such a phase, Situation-level sequencing and outcome checks cannot recover the episode. The framework organizes, dispatches, and verifies available capabilities; it does not create a missing low-level capability. This bounds the current claim to tasks whose required phases are covered by the supplied VLA and control primitives.

\begin{table}[!t]
\centering
\small
\setlength{\tabcolsep}{3pt}
\renewcommand{\arraystretch}{1.1}
\begin{tabular}{@{\hspace{2pt}}lcc@{\hspace{2pt}}}
\toprule
Method & \shortstack{Dishcloth hanging\\Success rate (\%)} & \shortstack{Situation stage\\score} \\
\midrule
Harness VLA (w/ situation) & {\footnotesize 0} & {\footnotesize 30} \\
PyRUA-Lean (w/ situation) & {\footnotesize 0} & {\footnotesize 25} \\
Spotter (w/ situation) & {\footnotesize 0} & {\footnotesize 37.5} \\
\midrule
SL(ours) & {\footnotesize\bfseries 70} & {\footnotesize\bfseries 92.5} \\
\bottomrule
\end{tabular}
\caption{Situation-context ablation on dishcloth hanging. Each method is
evaluated on 10 episodes; the table reports the mean success rate and mean
Situation stage score. The stage score assigns 25 points to each of four
stages, for a maximum of 100 points.}
\label{tab:real-ablations}
\end{table}

\section{Conclusion}
\label{sec:conclusion}

We introduced Situated Learning, a demonstration-driven framework that turns
multimodal robot trajectories without phase annotations into a task-specific
Situation. Each phase binds a local goal, physical entry and exit conditions,
an assigned skill, and demonstration-derived references, linking
phase-conditioned VLA policies with local controllers. A Situated Agent uses
this representation to select demonstrated paths and verify outcomes before
handoff.

Across six selected RoboDojo tasks, Situated Learning reaches a 27.3\%
macro-average success rate versus 15.3\% for PyRUA-Lean; on six real-robot
tasks, it reaches 46\% versus 28\% for $\pi_{0.5}$ and 11\% for DM0.5. The
dishcloth ablation reaches 76\% success, while context-only agents complete no
episode, showing the value of executable phase materials and outcome checks.
The 0\% result on sweep\_blocks marks a scope boundary: coordination
cannot replace missing low-level skills. Expanding the skill library and
adding recovery behaviors for longer contact sequences are natural next steps.

\section*{LLM Usage Statement}
Large language models were used to assist with manuscript writing and code implementation, including editing and refining author-produced text and code. The authors take full responsibility for all submitted content, regardless of any LLM or AI-tool use.

{
    \small
    \bibliographystyle{ieeenat_fullname}
    \bibliography{main}
}

\clearpage
\newcommand{\supplementarycontents}{%
    \begingroup
    \color{black}
    \normalsize
    \setlength{\parindent}{0pt}
    \setlength{\parskip}{1pt}
    {\large\bfseries Supplementary Contents\par}
    \vspace{7pt}
    \noindent\hyperref[sec:suppl-hardware-specifications]{S1. Hardware Specifications}\dotfill\pageref{sec:suppl-hardware-specifications}\par
    \noindent\hyperref[sec:suppl-additional-task-details]{S2. Additional Task Details}\dotfill\pageref{sec:suppl-additional-task-details}\par
    \noindent\hyperref[sec:suppl-situated-learning]{S3. Situated Learning}\dotfill\pageref{sec:suppl-situated-learning}\par
    \noindent\hspace{1.5em}\hyperref[sec:suppl-action-sequences]{S3.1. Generating Source-Preserving Action Sequences}\dotfill\pageref{sec:suppl-action-sequences}\par
    \noindent\hspace{1.5em}\hyperref[sec:suppl-overview-analysis]{S3.2. Overview Analysis}\dotfill\pageref{sec:suppl-overview-analysis}\par
    \noindent\hspace{1.5em}\hyperref[sec:suppl-detailed-analysis]{S3.3. Detailed Analysis}\dotfill\pageref{sec:suppl-detailed-analysis}\par
    \noindent\hspace{1.5em}\hyperref[sec:suppl-situation-graph]{S3.4. Consolidating Demonstrations into a Directed Graph}\dotfill\pageref{sec:suppl-situation-graph}\par
    \noindent\hspace{1.5em}\hyperref[sec:suppl-situation-binding]{S3.5. Learning Localization and Binding Skills}\dotfill\pageref{sec:suppl-situation-binding}\par
    \noindent\hyperref[sec:suppl-situation]{S4. Situation}\dotfill\pageref{sec:suppl-situation}\par
    \noindent\hspace{1.5em}\hyperref[sec:suppl-situation-interface]{S4.1. Situation Representation and Phase Graph}\dotfill\pageref{sec:suppl-situation-interface}\par
    \noindent\hspace{1.5em}\hyperref[sec:suppl-situation-publication]{S4.2. Graph Compilation and Publication}\dotfill\pageref{sec:suppl-situation-publication}\par
    \noindent\hspace{1.5em}\hyperref[sec:suppl-situation-prompt]{S4.3. Phase Contract Interface}\dotfill\pageref{sec:suppl-situation-prompt}\par
    \noindent\hspace{1.5em}\hyperref[sec:suppl-key-walkthrough]{S4.4. Branch-Aware Phase Graph Example}\dotfill\pageref{sec:suppl-key-walkthrough}\par
    \noindent\hyperref[sec:suppl-situated-agent]{S5. Situated Agent}\dotfill\pageref{sec:suppl-situated-agent}\par
    \noindent\hspace{1.5em}\hyperref[sec:suppl-agent-path-selection]{S5.1. Route Selection and Branching}\dotfill\pageref{sec:suppl-agent-path-selection}\par
    \noindent\hspace{1.5em}\hyperref[sec:suppl-agent-execution]{S5.2. Execution Loop and Capability Dispatch}\dotfill\pageref{sec:suppl-agent-execution}\par
    \noindent\hspace{1.5em}\hyperref[sec:suppl-agent-localization]{S5.3. Localization and Geometric Adaptation}\dotfill\pageref{sec:suppl-agent-localization}\par
    \noindent\hspace{1.5em}\hyperref[sec:suppl-agent-review]{S5.4. Completion Review and Traceability}\dotfill\pageref{sec:suppl-agent-review}\par
    \noindent\hyperref[sec:suppl-model-usage]{S6. Model Usage and API Efficiency}\dotfill\pageref{sec:suppl-model-usage}\par
    \noindent\hspace{1.5em}\hyperref[sec:suppl-learning-usage]{S6.1. Offline Learning}\dotfill\pageref{sec:suppl-learning-usage}\par
    \noindent\hspace{1.5em}\hyperref[sec:suppl-online-api-usage]{S6.2. Amortized API Calls in Simulation}\dotfill\pageref{sec:suppl-online-api-usage}\par
    \noindent\hyperref[sec:suppl-training-details]{S7. Training Details}\dotfill\pageref{sec:suppl-training-details}\par
    \noindent\hspace{1.5em}\hyperref[sec:suppl-training-data]{S7.1. Training Data and Recording Statistics}\dotfill\pageref{sec:suppl-training-data}\par
    \noindent\hspace{1.5em}\hyperref[sec:suppl-training-configuration]{S7.2. Training Configuration}\dotfill\pageref{sec:suppl-training-configuration}\par
    \noindent\hyperref[sec:suppl-deployment-details]{S8. Deployment Details}\dotfill\pageref{sec:suppl-deployment-details}\par
    \noindent\hyperref[sec:suppl-walle-platform]{S9. WALLE Platform}\dotfill\pageref{sec:suppl-walle-platform}\par
    \noindent\hspace{1.5em}\hyperref[sec:suppl-walle-architecture]{S9.1. A Layered Platform for Embodied-AI Experiments}\dotfill\pageref{sec:suppl-walle-architecture}\par
    \noindent\hspace{1.5em}\hyperref[sec:suppl-walle-lifecycle]{S9.2. The Experiment Lifecycle}\dotfill\pageref{sec:suppl-walle-lifecycle}\par
    \noindent\hspace{1.5em}\hyperref[sec:suppl-walle-artifacts]{S9.3. Versioned Artifacts and Runtime Isolation}\dotfill\pageref{sec:suppl-walle-artifacts}\par
    \noindent\hspace{1.5em}\hyperref[sec:suppl-walle-integration]{S9.4. Situated Learning as a WALLE Workload}\dotfill\pageref{sec:suppl-walle-integration}\par
    \endgroup
}
\maketitlesupplementary
\AddToShipoutPicture*{%
    \AtTextUpperLeft{%
        \put(0,-92pt){%
            \makebox[\textwidth][l]{%
                \begin{minipage}[t]{\textwidth}
                    \supplementarycontents
                \end{minipage}%
            }%
        }%
    }%
}
\clearpage

\setcounter{section}{0}
\setcounter{table}{0}
\setcounter{figure}{0}
\renewcommand{\thesection}{S\arabic{section}}
\renewcommand{\thesubsection}{\thesection.\arabic{subsection}}
\renewcommand{\thetable}{S\arabic{table}}
\renewcommand{\thefigure}{S\arabic{figure}}
\renewcommand{\theHsection}{supp.\arabic{section}}
\renewcommand{\theHsubsection}{supp.\arabic{section}.\arabic{subsection}}
\renewcommand{\theHtable}{supp.\arabic{table}}
\renewcommand{\theHfigure}{supp.\arabic{figure}}

\section{Hardware Specifications}
\label{sec:suppl-hardware-specifications}

The real-robot experiments use an IMetaY1 bimanual manipulation platform based
on the X-One/Y1 system. The sensing configuration comprises three
policy-facing RGB cameras---one head-mounted camera and two wrist-mounted
cameras---and a separate RealSense D435i stereo camera for auxiliary
environment-side localization. The D435i images are not provided as inputs to
the agent or VLA policies. This hardware and sensing configuration is used
consistently throughout the real-robot evaluation; the simulated embodiment
and its evaluation protocol are described in Sec.~\ref{sec:suppl-deployment-details}.

\begin{figure*}[!t]
    \centering
    \begin{minipage}[t]{0.48\textwidth}
        \centering
        \includegraphics[height=0.646\textwidth,trim=82 0 82 0,clip]{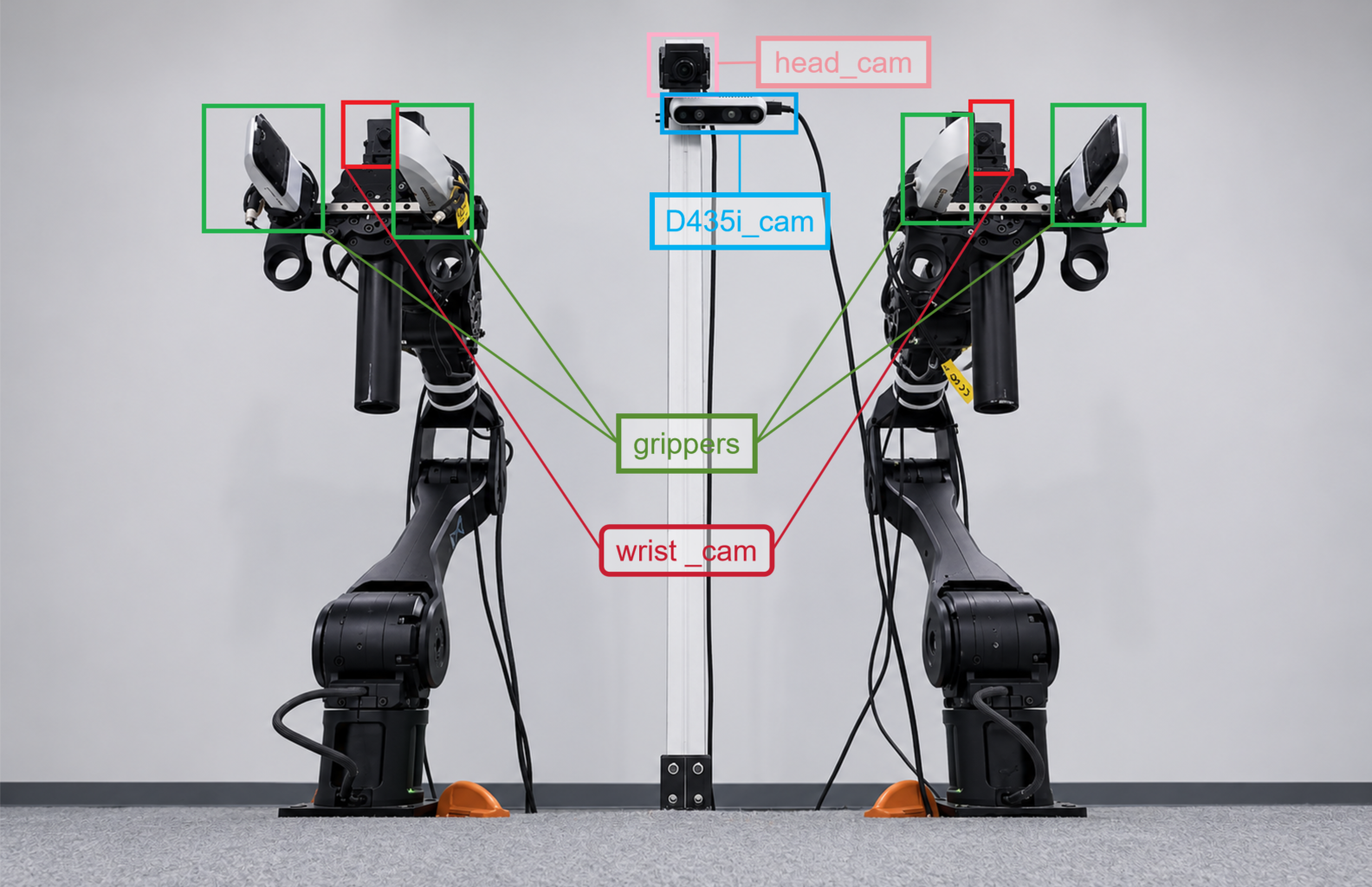}\\[-1pt]
        \small Front view
    \end{minipage}
    \hfill
    \begin{minipage}[t]{0.48\textwidth}
        \centering
        \includegraphics[height=0.646\textwidth]{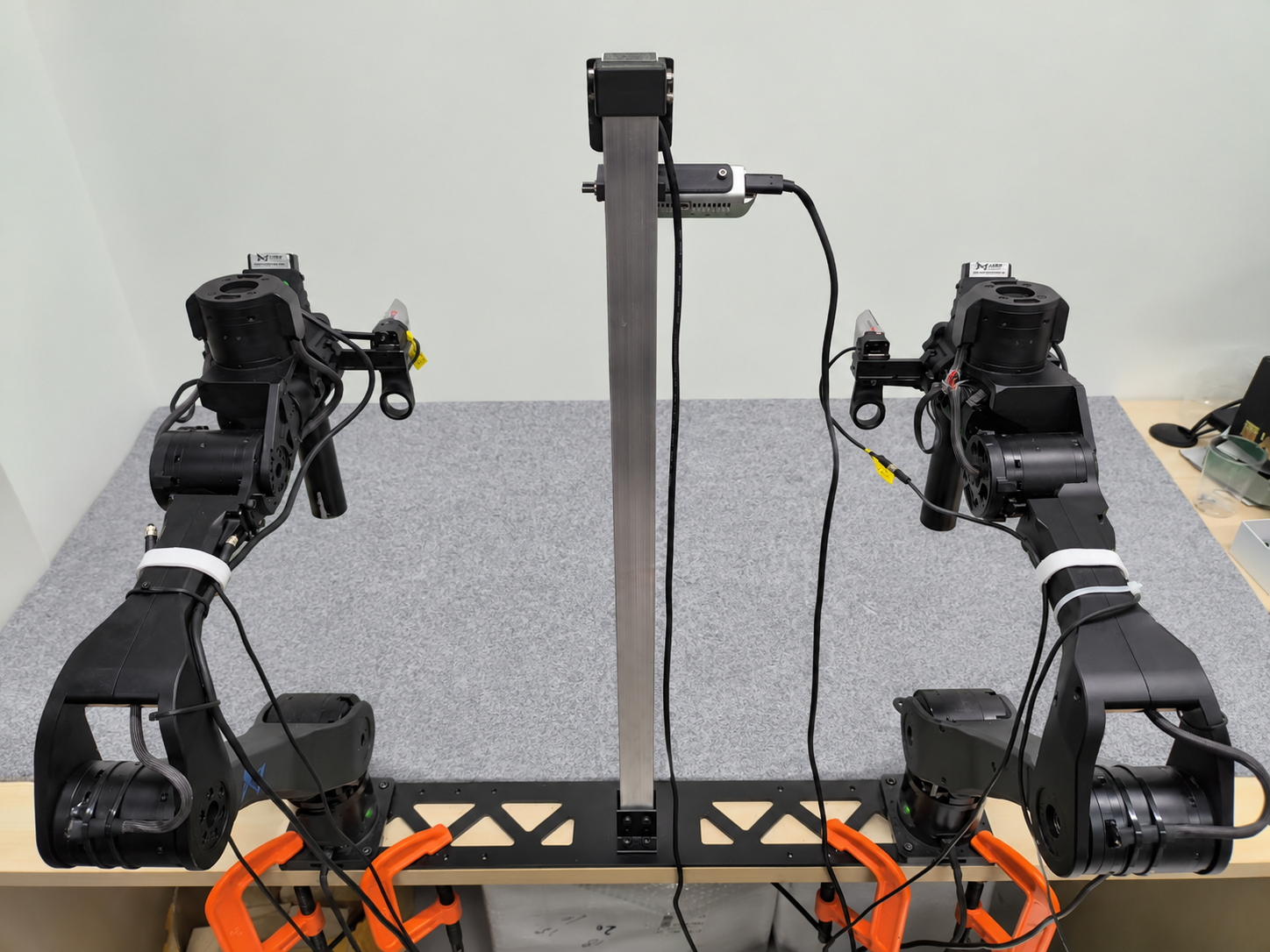}\\[-1pt]
        \small Rear view
    \end{minipage}
    \caption{Front and rear views of the real-robot platform. The platform is
    an IMetaY1 dual-arm system based on X-One/Y1. The front view annotates the
    grippers, wrist cameras, head camera, and D435i camera. The two wrist cameras
    and the head camera provide RGB observations to the agent and VLA policies,
    whereas the D435i camera is used for auxiliary environment-side
    localization.}
    \label{fig:suppl-robot-platform}
\end{figure*}

\vspace{0pt}

\paragraph{Robot platform and end-effectors.} The platform comprises two
six-joint arms, each equipped with a coupled gripper, and is operated in
position-control mode at 30~Hz. The two arm bases are symmetrically offset by
$\pm 0.28$~m along the $Y$ axis of the robot base frame.

\vspace{-0.8em}
\paragraph{Calibration and execution safety.} We define $T_A^B$ as the
transform from frame $B$ to frame $A$, use $\texttt{base\_link}$ as the robot
base frame, express metric quantities in meters, and adopt the optical-frame
convention in which $x$, $y$, and $z$ point right, down, and forward,
respectively. The TCP reference is obtained from tool calibration and is used
when transforming target-relative trajectories to the robot frame. For
situation-guided control, demonstrated TCP references are transferred to
the live target using calibrated target geometry and tool offsets, then mapped
to the robot-link frame before dispatch. The robot adapter checks joint limits,
start-state consistency, velocity and acceleration bounds, trajectory
validity, and collision constraints before executing a trajectory.

\vspace{-0.8em}
\paragraph{Camera system and observation streams.} The two wrist-mounted
cameras and the head-mounted RGB camera provide the synchronized RGB
observations used by the agent and VLA policies. The RealSense D435i provides
auxiliary RGB and stereo-infrared observations for environment-side
localization only. The wrist cameras use eye-in-hand calibration, whereas the
head-mounted RGB camera and the D435i use fixed eye-to-hand extrinsic
calibration.

\noindent\textbf{Recorded camera-stream configuration.}
\begin{center}
\vspace{-0.45em}
\scriptsize
\renewcommand{\arraystretch}{1.0}
\begin{tabular}{@{\hskip 2pt}>{\centering\arraybackslash}m{0.18\columnwidth}@{\hskip 2pt}>{\centering\arraybackslash}m{0.23\columnwidth}@{\hskip 2pt}>{\centering\arraybackslash}m{0.31\columnwidth}@{\hskip 2pt}>{\centering\arraybackslash}m{0.08\columnwidth}@{\hskip 2pt}}
\toprule
Physical camera & Dataset stream & Resolution and encoding & Rate \\
\midrule
Head RGB & \texttt{cam\_head} & $640\times480$, H.264, YUV420P & 30 FPS \\
Left wrist RGB & \texttt{cam\_left\allowbreak\_wrist} & $640\times480$, H.264, YUV420P & 30 FPS \\
Right wrist RGB & \texttt{cam\_right\allowbreak\_wrist} & $640\times480$, H.264, YUV420P & 30 FPS \\
D435i RGB & \texttt{d435i} & $1920\times1080$, H.264, YUV420P & 2 FPS \\
D435i IR left & \texttt{d435i\_ir\_left} & $1280\times800$, HEVC, grayscale & 2 FPS \\
D435i IR right & \texttt{d435i\_ir\allowbreak\_right} & $1280\times800$, HEVC, grayscale & 2 FPS \\
\bottomrule
\end{tabular}
\vspace{-0.45em}
\end{center}

\vspace{-0.8em}
\paragraph{Action interface.} The deployed robot interface exposes a 14-dimensional control space ordered as
the six joint targets and one gripper target for the left arm, followed by the
corresponding seven targets for the right arm. Joint targets are represented in
radians, whereas gripper targets are absolute opening values in the range
$[0,1]$, with 0 denoting a closed gripper and 1 denoting an open gripper. The
policy outputs absolute joint and gripper targets rather than target
increments.

Figure~\ref{fig:suppl-robot-platform} presents the front and rear views of the
platform and identifies the principal sensing and manipulation components.

\clearpage
\section{Additional Task Details}
\label{sec:suppl-additional-task-details}

We evaluate six manipulation tasks on the real robot. At the beginning of each rollout, the robot returns to the same predefined initial pose, while an operator places the physical task objects for that rollout; consequently, object placement can vary across rollouts. Human intervention is not allowed after a rollout begins.

\paragraph{Backpack zipper.} Backpack zipper requires the two arms to hold and expose the backpack while the zipper pull remains at a variable location on the table. The robot must repeatedly adjust the backpack pose as it draws the zipper along the lower edge, while maintaining a stable coupling between the gripper and the small zipper pull. The task is considered successful when the zipper is fully opened.

\paragraph{Wallet zipper.} Wallet zipper starts from a prescribed grasp of the wallet that keeps its pose stable under manipulation. The robot must then transfer the wallet accurately between the two hands and reorient it into a pose that exposes the zipper pull for the next grasp, while preserving support throughout the handover. The challenge is therefore a sequence of phase-local contacts and a physical handover: a control grasp can provide the precise zipper-pull acquisition after the wallet has been brought to the suitable pose. The task is considered successful when the zipper is fully opened.

\paragraph{Dishcloth hanging.} Dishcloth hanging begins with a fine-grained acquisition in which the robot must precisely grasp a corner of the dishcloth that lies close to the tabletop. After acquiring the cloth, the robot moves it over the hanger and releases it, then grasps the hanger, lifts and rotates it, and places it on the clothes rod while preserving the cloth placement. The initial tabletop-level contact is the critical control-grasp phase: a target-localized grasp reference and gripper-closure event establish the hold needed for the later object transfer and handover. The task is considered successful when the dishcloth is hanging on the hanger and the hanger is hanging on the clothes rod.

\paragraph{Buckle release.} Buckle release requires the robot to locate and pinch each small backpack buckle accurately before lifting the attached strap. The buckle is difficult to localize precisely, and an unstable pinch prevents the subsequent lift from releasing the strap; the robot must therefore retain the buckle while executing the release operation on one side and then repeat it on the other side. This exposes the role of a control grasp that uses target localization and a verified closure reference to establish a stable contact before the release phase. The task is considered successful when both strap sliders are released by more than half of their available range.

\paragraph{Drawstring slider.} Drawstring slider requires the robot to first acquire a very small cord slider whose position varies across episodes. After this precise grasp, the robot must keep the slider held while acquiring the drawstring below it and execute the coordinated pull that moves the cord against the slider. The central difficulty is thus the transition from a variable-position, fine-grained control grasp to a two-hand pull with an explicit physical handover condition; the control-grasp reference supplies the stable slider contact needed for the later operation. The task is considered successful when the cord is tightened enough to bind the rope to the plastic bucket.

\paragraph{Handbag zipper.} Handbag zipper requires both arms to hold the bag and expose its zipper pull by shaping and tensioning the lower fabric rims. Once the pull is exposed, the right hand must precisely grasp the small zipper pull while the other hand maintains the bag brace, after which the pull is drawn toward the upper end of the bag. The task directly combines situation-guided control for a fine-grained pull acquisition with a phase handover from bag stabilization to zipper pulling: the control grasp establishes the target-relative contact and closure before the pull phase is allowed to proceed. The task is considered successful when the zipper is fully opened.

\begin{figure*}[t]
    \centering
    \includegraphics[width=\textwidth]{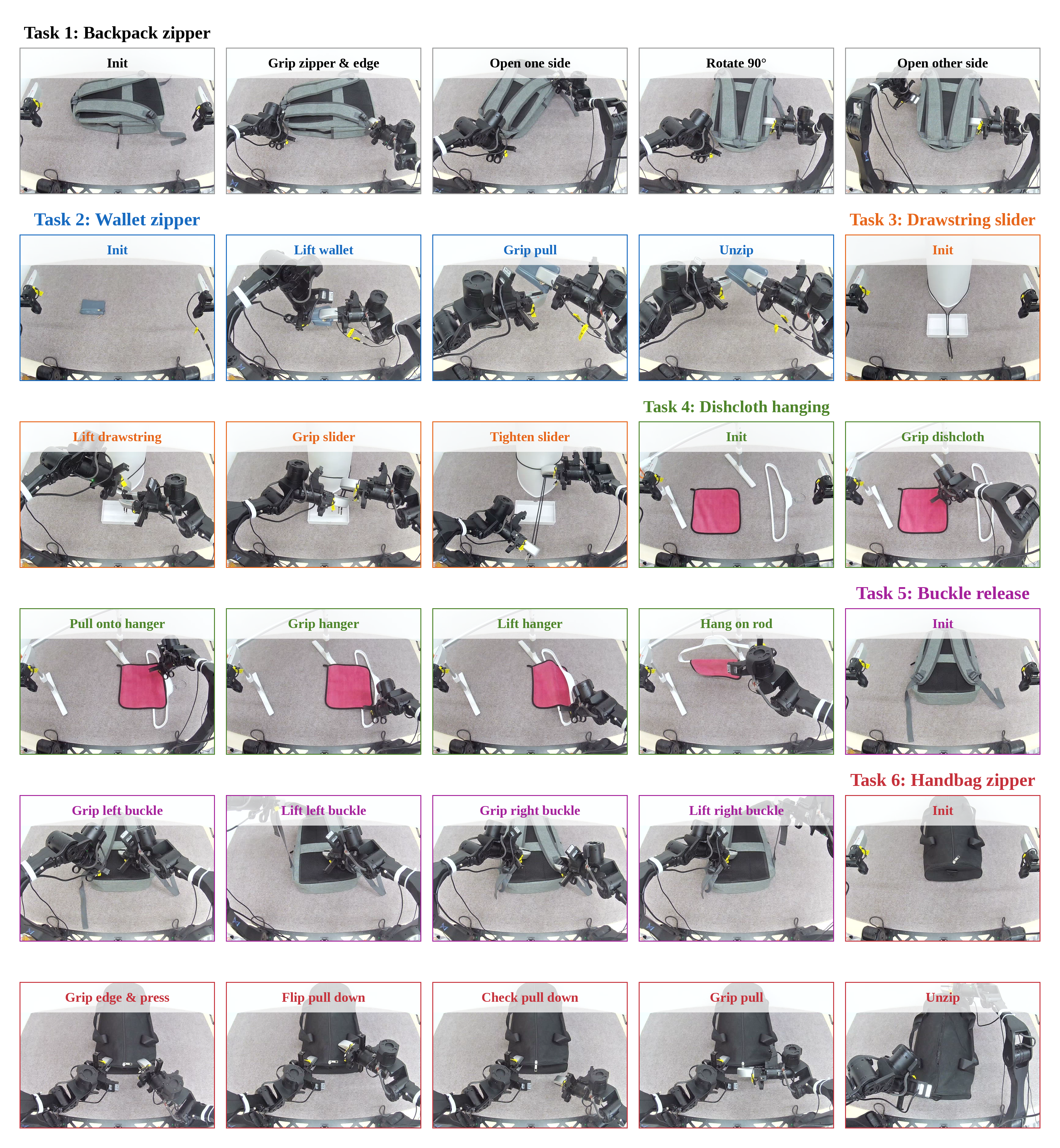}
    \caption{Multi-phase real-robot task sequences for the six evaluation tasks: backpack zipper, wallet zipper, drawstring slider, dishcloth hanging, buckle release, and handbag zipper. Each task is shown from left to right, starting from the initial state and proceeding through several successive manipulation phases. The phase labels indicate the ordered task structure used to describe the corresponding demonstrations and evaluation episodes.}
    \label{fig:suppl-task-sequences}
\end{figure*}

\paragraph{Task-sequence overview.} Figure~\ref{fig:suppl-task-sequences}
provides a visual overview of the six real-robot task sequences. Each colored
task group is arranged from left to right, beginning with the initial object
configuration and continuing through the successive manipulation phases. The
montage makes explicit that the benchmark is not a collection of isolated
single-step actions: the zipper tasks combine object stabilization with pull
acquisition, the drawstring and buckle tasks require precise contact before a
subsequent release or tightening motion, and dishcloth hanging combines object
transfer with a later hanger placement. The number and identity of phases vary
with the task, but every sequence exposes an ordered progression from setup to
the physical endpoint used for evaluation. The figure is intended as a compact
task-level summary; the detailed success criteria are given in the individual
descriptions above and in the evaluation protocol.

\paragraph{Common evaluation protocol.} All methods receive the same task
instruction within a task. Each episode begins after the robot returns to its
predefined initial pose and the operator places the physical object, so object
placement can vary across rollouts while the task goal and success criterion
remain fixed.

\newpage
\null
\newpage

\clearpage
\begin{figure*}[!t]
    \centering
    \includegraphics[width=\textwidth]{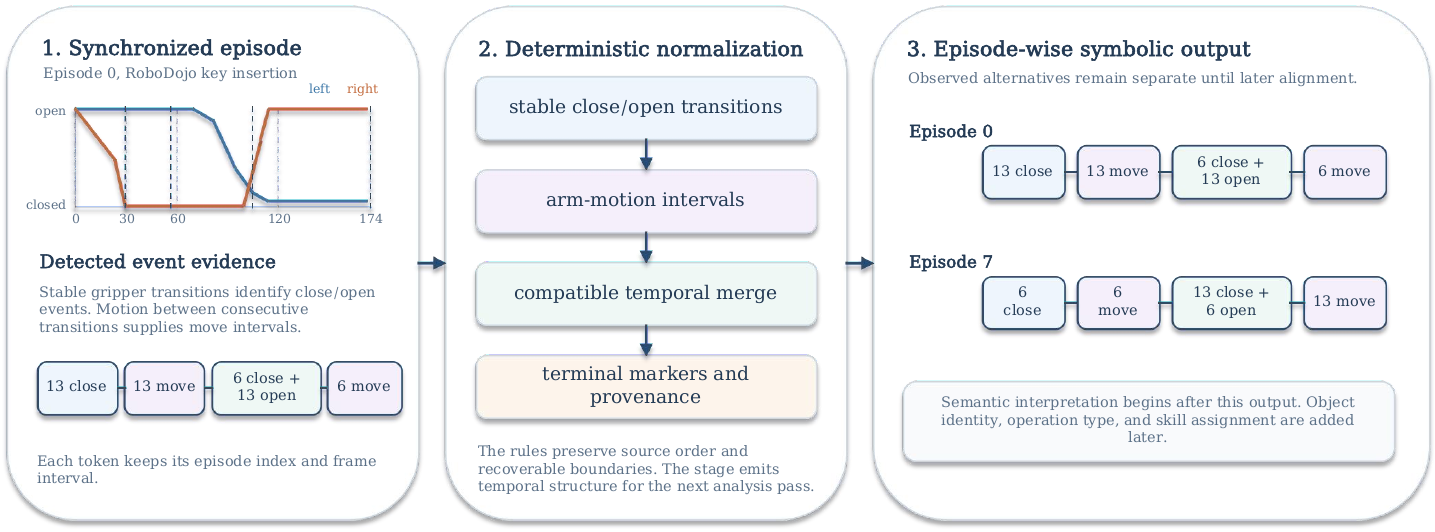}
    \caption{Source-preserving action-sequence generation for two real key-insertion episodes. The left panel shows synchronized gripper signals and accepted event boundaries. The center panel summarizes deterministic transition detection, motion-interval extraction, temporal merging, and provenance retention. The right panel shows the resulting episode-wise symbolic sequences, which provide the temporal interface for later semantic interpretation.}
    \label{fig:suppl-action-sequence-generation}
\end{figure*}

\section{Situated Learning}
\label{sec:suppl-situated-learning}

This section details how Situated Learning turns continuous demonstrations into the Situation consumed by the Situated Agent. The construction is organized around one traceable interface: every phase exposes a local objective, the physical facts required to start and finish it, the skill that can execute it, and evidence for the decision. The same representation therefore supports two downstream views. VLA training receives phase-indexed segments and instructions, while the execution stack receives paths, conditions, perception bindings, and motion references. The subsections below describe the construction in the order in which these artifacts are produced; figures are placed beside the corresponding construction step rather than collected as a separate gallery.

\subsection{Generating Source-Preserving Action Sequences}
\label{sec:suppl-action-sequences}

Action-sequence generation is the first construction stage. It reads the synchronized robot state, gripper state, arm-motion intervals, and recorded episode markers, then emits an ordered symbolic sequence for each episode. The detector operates independently for the two grippers. Stable close and open transitions define gripper events, while the motion between consecutive events defines move intervals. Compatible events are combined under the fixed temporal policy, including compound events such as \texttt{6\_close+13\_open}. Recorded terminal markers such as \texttt{control\_home} or \texttt{episode\_end} remain explicit in the timeline.

Figure~\ref{fig:suppl-action-sequence-generation} shows two real key-insertion episodes. The upper rows retain the measured gripper signals and accepted boundaries. The interval rows preserve the source frame ranges, and the final rows serialize the ordered tokens used by subsequent visual interpretation. The stage also records the episode index, event hand, and start and end frame for every token. Object identity, operation purpose, and skill assignment are deferred to the following interpretation stage.

\begin{figure}[H]\centering
\begin{promptbox}{Overview Prompt}
\hypertarget{prompt:overview}{}
\scriptsize\ttfamily
Read this chronological batch of eligible stages from the supplied main-camera views.\\
Return exactly one observation card per stage, in the supplied order.\\
Compare only the stage's time-distinct views; \texttt{start\_context} is the previous stage's end.\\
Describe visible hand motion, spatial target relation, and visible object motion in brief English.\\
Keep visible scene identity generic when hidden; use \texttt{unknown} when unsupported.\\
Treat jaw signals and red projected points as cues, never as contact, grasp, release, or success proof.\\
Do not merge stages or choose a controller; cite only supplied image IDs and return the observation schema.
\end{promptbox}
\caption{Overview prompt used to establish conservative temporal context.}
\label{fig:overview-prompt}
\end{figure}

\subsection{Overview Analysis}
\label{sec:suppl-overview-analysis}

The overview pass is a first-pass temporal read. Eligible coarse stages from one task window are grouped in batches of at most four, while pure open events and rule-confirmed resets are handled without a visual request. Each batch uses a deduplicated chronological main-camera timeline: a stage normally contributes its start, middle, and end views; when two contiguous stages share a boundary, the preceding stage's real end may be supplied as \texttt{start\_context}. That image keeps its original frame and stage identity and is not relabeled as the current stage's start. Wrist views are deliberately excluded from this pass. A close stage may additionally carry a red projected start reference, but the marker is only a location aid.

The model returns exactly one concise observation card per supplied stage, containing visible hand motion, target relation, visible object motion, actor, uncertainty, evidence IDs, and deterministic gripper-combination context. Jaw signals and projected points are attention cues: they do not establish contact, grasp, retention, release, success, or object identity. The overview neither groups stages nor selects a controller; it supplies provisional temporal context for the phase-local pass, which must re-read its own images. The exact instruction card is shown in Figure~\ref{fig:overview-prompt}.

\begin{figure}[H]\centering
\begin{promptbox}{Detailed Prompt}
\hypertarget{prompt:detailed}{}
\scriptsize\ttfamily
Read this stage's main start/middle/end and its labeled wrist evidence.\\
Single-hand moves use a 2$\times$3 grid with rows main then active wrist; close--open and dual moves use a 3$\times$3 grid with rows main, left wrist, right wrist.\\
Columns are synchronized start, middle, and end; cite the supplied tile IDs.\\
Use scene crops, projected start references, and episode/home references only as labeled location or appearance aids.\\
Judge each hand separately: contacted part, target relation, jaw change, retention, visible object effect, and evidence.\\
Classify the direct local effect as grasp, preparation, transport, manipulation, operation, placement, release, or idle.\\
Require visible destination engagement for placement and a known held object leaving the jaws for release.\\
Current images override context; keep hidden facts \texttt{unknown}; return exactly the JSON schema and a short reason.
\end{promptbox}
\caption{Detailed prompt used to resolve phase-local semantic and physical facts.}
\label{fig:detailed-prompt}
\end{figure}

\subsection{Detailed Analysis}
\label{sec:suppl-detailed-analysis}

The detailed pass is the phase-local visual interpretation. Each retained stage receives one image-bearing request; pure open events and rule-confirmed Home/reset stages are materialized by rules and do not invoke the visual model. An ordinary request contains the main-camera start, middle, and end views plus the boundary-event wrist end view. A single-hand move uses a synchronized 2$\times$3 grid (main row and active-wrist row); close--open and dual-move events use a synchronized 3$\times$3 grid (main, left wrist, and right wrist rows). Other close and dual-close stages retain the ordinary main triplet and their corresponding wrist-end views. Optional scene-detail crops, projected start references, and episode/home references are labeled context aids rather than contact evidence.

The request jointly resolves each hand's contacted part, target relation, jaw change, retention, visible object response, and local action. Its direct-effect vocabulary separates grasp, preparation, transport, manipulation, operation, placement, release, and idle. Placement requires visible destination engagement, insertion, settling, or contact; release requires evidence that a known held object leaves the jaws. Current main and wrist images have authority, while hidden facts remain \texttt{unknown}; task text, prior cards, gripper signals, and projected points cannot supply missing contact evidence. The independent response is strict JSON with current-stage image IDs and a short reason, and is checked for schema, phase coverage, evidence scope, and frame references. When joint review is explicitly enabled, one paired request additionally returns both stage facts and an explicit keep/merge-forward/drop-current boundary decision. The exact phase-local instruction is shown in Figure~\ref{fig:detailed-prompt}.

\subsection{Consolidating Demonstrations into a Directed Graph}
\label{sec:suppl-situation-graph}

The graph builder does not ask a model to reconstruct a global state matrix. It consumes the accepted episode-wise timelines and performs a deterministic, source-preserving consolidation before any branch condition is learned. The input to the procedure is a sequence of symbolic events per episode; the output is a set of canonical phases, source paths, and sparse successor relations. A phase is shared only after the corresponding source intervals have passed the same temporal and visual compatibility checks.

\paragraph{Time-aligned recursive consolidation.}
The procedure processes action sequences one at a time. For the current sequence and current timeline position, it finds all other sequences that contain an unconsumed action at the same aligned time and with the same complete action signature. The signature includes the event type, hand participation, gripper transition, and the observed held-object state; it is not merely a phase number or a natural-language label. These matches form one time-point action set. Their continuous common interval endpoints, denoted $l$ and $r$, delimit a candidate block. The builder consumes and marks every matched action at that time point together, then recursively processes the remaining unconsumed blocks. This prevents a single sequence from being consumed twice and prevents a longer match in one episode from swallowing an independent action in another.

\begin{algorithm}[t]
\caption{Time-aligned recursive consolidation before branch classification.}
\label{alg:timeline-consolidation}
\small
\begin{algorithmic}[1]
\Require source sequences $\mathcal{S}$ and complete action signature $\sigma$
\Ensure canonical phases, source paths, and branch candidates
\ForAll{$s\in\mathcal{S}$}
    \ForAll{aligned times $t$ in $s$}
        \If{$(s,t)$ is already consumed}
            \State \textbf{continue}
        \EndIf
        \State $M\gets\{a\mid a$ is unconsumed in $u\in\mathcal{S},$
        \Statex \hspace{\algorithmicindent}$\operatorname{time}(a)=t\ \land\ \sigma(a)=\sigma(s,t)\}$
        \If{$M=\varnothing$}
            \State \textbf{continue}
        \EndIf
        \State $\mathcal{B}\gets\Call{IntervalsFromCommonEndpoints}{M}$
        \State \Call{ConsumeAndColour}{all actions in $M$ at $t$}
        \ForAll{$B=(l,r)\in\mathcal{B}$}
            \State \Call{Emit}{$B$, sources $M$, evidence $\operatorname{frames}(M)$}
            \State \Call{ProcessRemainingBlocks}{$B$}
        \EndFor
    \EndFor
\EndFor
\State $\mathcal{C}\gets\Call{CompatibleBlocks}{\mathcal{B}}$
\State $\mathcal{P}\gets\Call{CreateCanonicalPhases}{\mathcal{C}}$
\State $\mathcal{G}\gets\Call{ClassifyEntryGuards}{\mathcal{P}}$
\end{algorithmic}
\end{algorithm}

The interval operation is deliberately stricter than matching sequence indices. For example, if sequence A and sequence B share the same actions at positions $[0,1]$, that prefix can be compared as one block. If A later merges $[2,3]$ while B retains action $2$ as an independent interval, the two later pieces are not the same common subsequence. Likewise, a common close event is only a candidate until the images establish compatible contact, target part, and execution method. The algorithm never re-cuts the original frames, invents an intermediate phase, or joins two different grasping or placement methods merely because their event tokens are equal.

\begin{figure*}[!t]
    \centering
    \includegraphics[width=\textwidth]{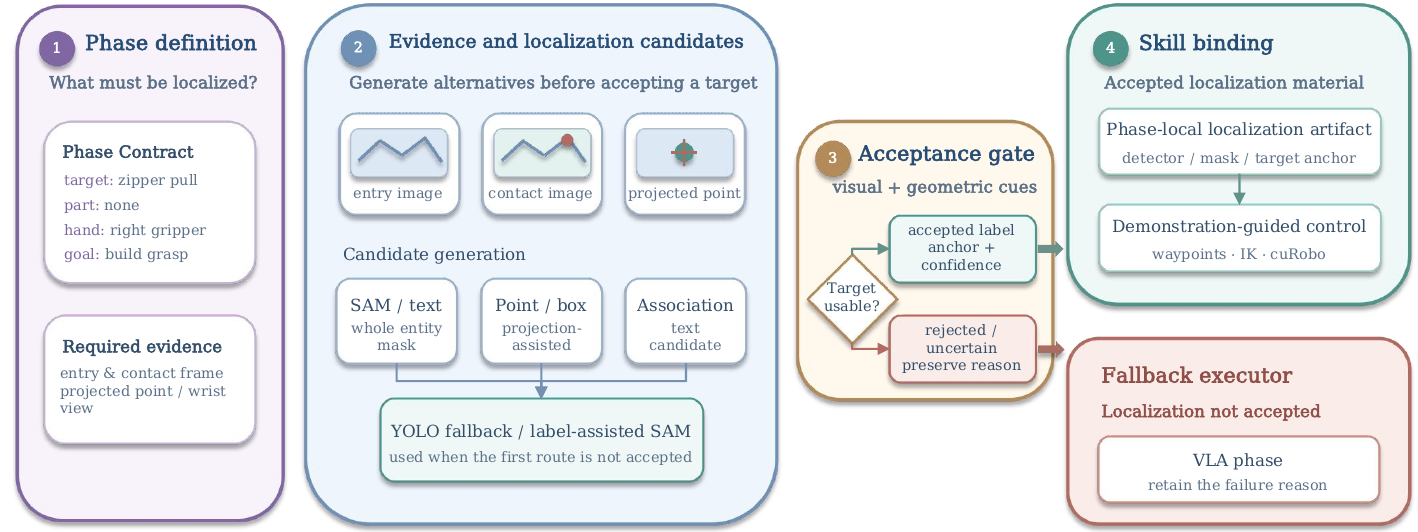}
    \caption{Phase-local localization learning and skill binding. A phase contract defines the target and required evidence; candidate masks, points, boxes, and reference projections are screened by visual and geometric checks. Accepted localization becomes a reusable control material, while rejected or uncertain candidates preserve their reason and fall back to a VLA phase.}
    \label{fig:suppl-localization-binding}
\end{figure*}

After deterministic blocking, the corresponding source images are compared in bounded groups. The comparison first checks timeline support, then gripper change and whether each hand starts or ends with a held object, then operation type, target part, and execution method. Main-view start/end evidence and the appropriate grasp or placement wrist evidence remain attached to each occurrence. Only blocks that pass this comparison become one canonical phase; all source episode/frame references, $l/r$ boundaries, and rejected reasons remain in the report. Thus the public graph contains canonical phases, original source paths, branch guards, and localization/control references without losing the demonstrated alternatives.

Finally, every true multi-successor location is treated as a branch candidate. The branch request receives only the local entry context and balanced source evidence for those successors. It compares target-relative position, orientation, visibility, and accessibility and stores the condition with its evidence. An unresolved comparison remains unresolved and does not become an executable guard. This keeps branch classification downstream of alignment and consolidation while preventing it from silently changing the action segmentation.

The contract below makes this boundary explicit: the graph stores the semantic
decision and its evidence, while the later localization stage fills the
accepted skill material. The key-insertion walkthrough then shows how two
demonstrated alternatives remain separate until their entry guards are
classified.

\subsection{Learning Localization and Binding Skills}
\label{sec:suppl-situation-binding}

After graph construction, localization is learned for each phase and recognition group. Figure~\ref{fig:suppl-localization-binding} summarizes this phase-local screening and skill-binding process. The service selects among text- or point-prompted segmentation, reference-point banks, and phase-local pose models according to the target semantics and available sensors. Representative results are screened for identity, mask extent, contact-point clarity, and projection support. Coverage and geometric checks are computed over the participating episodes, and the selected method together with its model or reference-bank hash is frozen in the phase material.

For a control candidate, the service extracts a target anchor, target-relative TCP trajectory, gripper closure event, and terminal hold from the source interval. Stereo or RGB-D reconstruction, calibration, planner feasibility, and collision checks determine whether the material can be used for situation-guided control. Each phase is then bound to accepted control material, a VLA, or a recorded Home/Hold primitive, with the binding rationale retained in the contract. This decision makes the skill field an explicit capability statement grounded in the demonstration.

The acceptance gate is deliberately separate from physical grasp success: it
decides whether localization and geometry are usable, while execution review
verifies the achieved outcome later.

\clearpage

\begin{figure*}[!t]
    \centering
    \includegraphics[width=\textwidth]{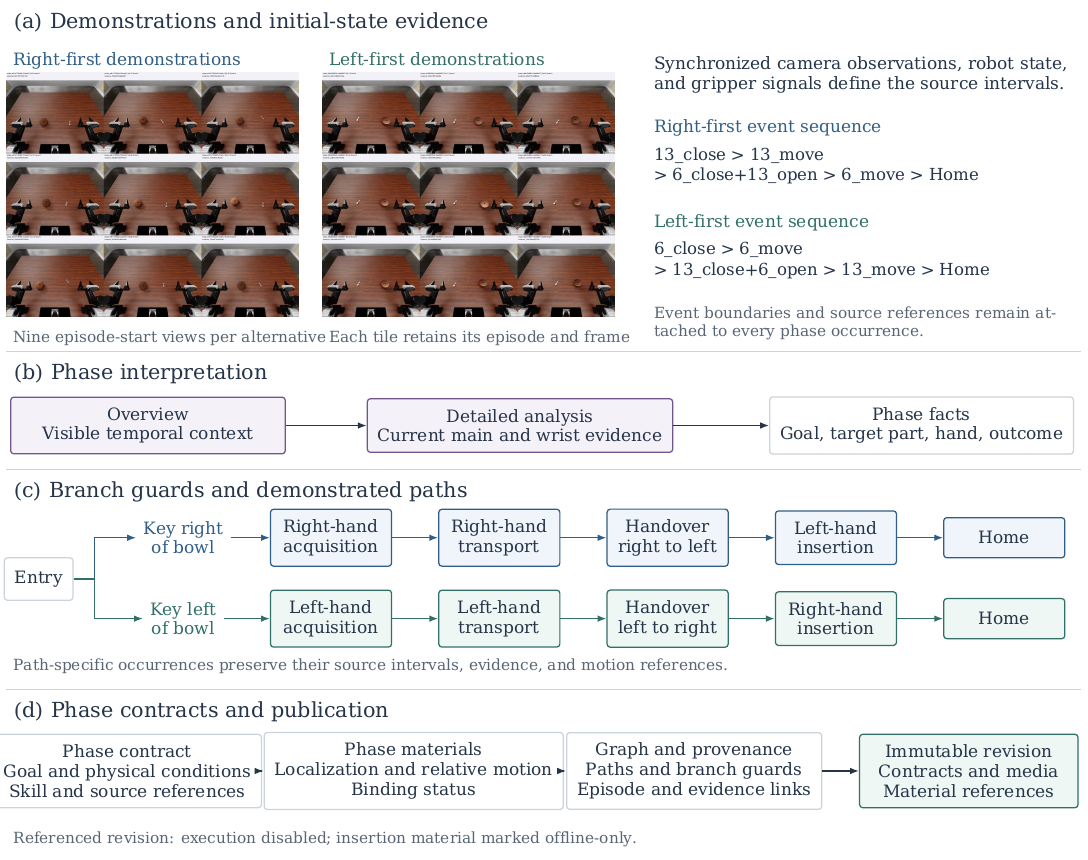}
    \caption{A branch-aware key-insertion Situation. The demonstrated
    entry alternatives remain separate graph routes, while shared phase
    contracts, branch guards, and source evidence remain explicit until
    publication.}
    \label{fig:suppl-key-walkthrough}
\end{figure*}

\section{Situation}
\label{sec:suppl-situation}
\setlength{\parskip}{0pt}

Situated Learning produces a versioned \emph{Situation} as the interface between learned task structure and execution. A Situation is a task-level artifact, not a copy of the demonstrations and not a policy checkpoint. It combines the task goal, state conditions, a phase graph, phase contracts, capability and localization materials, evidence, and provenance. The phase graph is one structural component of the Situation: it describes how phase nodes can be connected and where demonstrated alternatives diverge. A published Situation revision freezes this graph together with its referenced contracts and materials. This section describes the complete Situation representation and its publication boundary; graph construction is described in Sec.~\ref{sec:suppl-situated-learning}, and runtime selection and execution are described in Sec.~\ref{sec:suppl-situated-agent}.

\subsection{Situation Representation and Phase Graph}
\label{sec:suppl-situation-interface}

The Situation has several related parts.  The \emph{goal} states the task
objective.  \emph{Conditions} name physical facts that can be required,
established, or handed off by a phase.  The \emph{phase graph} contains phase
nodes and transitions annotated by entry or branch conditions.  A valid ordered
projection of this graph is an \emph{execution route}.  The on-disk v2
manifest keeps these routes as serialized \texttt{paths} for compatibility
with the implementation, but this field is only the storage form of a route;
it is not the name of the Situation representation.  The Situation further
associates the graph with phase contracts, capability bindings, localization
references, evidence, and provenance.

Each phase node has a phase contract.  Its stable interface is the phase
identifier, local prompt, goal, required conditions, established conditions,
handoff conditions, completion evidence, capability, and optional control
profile.  The contract is deliberately local: it states what must be true at
the phase boundary and what the phase is expected to establish, without
re-describing the entire task.  A contract can be referenced by more than one
execution route when the routes share the same operation; source-specific
references and control provenance remain attached to the contract rather than
being discarded by that sharing.

The graph also preserves alternatives.  A branch guard selects among
transitions when the current scene satisfies one demonstrated entry condition;
it does not invent a new route or replace a missing phase.  A recovery relation
refers back to an existing phase and condition, so recovery remains part of the
same graph rather than becoming an unrecorded side procedure.  Home and other
control phases remain ordinary graph nodes with their own capabilities, while
the task-level goal is expressed independently of those control nodes.

\subsection{Graph Compilation and Publication}
\label{sec:suppl-situation-publication}

Situation publication is a compilation boundary.  It consumes the accepted
phase graph and the phase-level contracts produced by Situated Learning; it
does not re-interpret demonstrations, re-group phases, or perform another
visual analysis.  The compiler maps source phase identities to phase-contract
references, records the ordered execution routes and guards, attaches accepted
references and control materials, and writes an immutable Situation revision.

The compact manifest contains the Situation identity, goal, conditions, route
references, phase-contract references, and provenance.  Each referenced
contract is stored separately so that the graph can be inspected without
embedding all media and control data in one document.  A representative
revision has the following conceptual layout:

\begin{lstlisting}[style=paper-code,caption={Conceptual layout of a published Situation revision.},label={lst:situation-layout}]
situation_<id>/rev_<id>/
  situation.json                 % graph manifest and route references
  phase_contracts/<phase_id>.json
  references/<phase_id>/...      % evidence and localization references
  capabilities/<phase_id>/...    % accepted execution materials
  media/...                      % previews and supporting media
\end{lstlisting}

\begin{figure}[!t]
\centering
\includegraphics[width=\columnwidth]{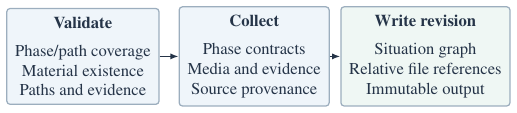}
\caption{Situation publication compiles the accepted phase graph,
contracts, and material references into an immutable revision.}
\label{fig:suppl-publication}
\end{figure}

Publication checks that the graph is structurally complete: every route refers
to known phase nodes, every phase is reachable, every contract agrees with its
capability, and every declared reference or material is present and bound to
the revision.  These checks are deterministic and occur after the learning
decisions have been accepted.  The result is a versioned object that can be
loaded by the Situated Agent without relying on the temporary analysis state.
Figure~\ref{fig:suppl-publication} summarizes this compilation boundary.

\begin{figure}[!t]
    \centering
    \begin{promptbox}{Phase Contract JSON}
    \hypertarget{prompt:serialized-contract}{}
    \hypertarget{lst:situation-contract}{}
    \begin{lstlisting}[style=paper-code,language=json,tabsize=2]
{
  "id": "p03",
  "prompt": "Grasp the zipper pull with the right hand.",
  "goal": "Zipper pull enclosed by the right gripper.",
  "requires": ["bag_braced"],
  "establishes": ["pull_enclosed"],
  "handoff": [],
  "completion_evidence": "Accepted source event e17_s03; outcome unverified.",
  "capability": {
    "kind": "demonstration_grasp",
    "candidate": {"candidate_id": "cand_p03"}
  },
  "control_profile": {
    "schema_version": 1,
    "sources": [{"source_id": "e17_s03",
      "action_requirements": {}, "control_assessment": {},
      "execution_binding": {"skill": "demonstration_grasp",
        "method": "control", "online_ready": false}}],
    "execution_binding": {"skill": "demonstration_grasp",
      "method": "control", "online_ready": false}
  }
}
    \end{lstlisting}
    \end{promptbox}
    \caption{Phase-graph-to-contract interface. A phase node is serialized as a
    local contract containing its goal, conditions, completion evidence,
    capability, and control provenance.}
    \label{fig:situation-code}
\end{figure}

\subsection{Phase Contract Interface}
\label{sec:suppl-situation-prompt}

Figure~\ref{fig:situation-code} shows the interface between the accepted graph
and a phase contract.  The alignment request is text-only: it preserves the
accepted phase identifiers, source order, execution routes, and provenance
rather than introducing new visual evidence.  The compiler then binds the
contract to the phase node and its accepted materials.  The contract is used
in two directions.  Its prompt, source interval, and provenance select
phase-local training and reference material; its conditions, completion
criterion, capability, and control profile are consumed by the Situated Agent
at execution time.  Thus the contract is the narrow interface between the
learning result and the executable graph.

The contract does not replace the graph.  The graph determines which phase
nodes may follow one another and under which guards; the contract determines
what one node means and how its outcome is checked.  This separation allows a
shared phase contract to appear in several execution routes while preserving
the route-specific transitions and entry evidence.

\subsection{Branch-Aware Phase Graph Example}
\label{sec:suppl-key-walkthrough}

Figure~\ref{fig:suppl-key-walkthrough} illustrates a published key-insertion
Situation.  Deterministic event processing supplies two ordered demonstrations
with different initial grasp hands:

\begin{center}
\small\ttfamily
13\_close $\rightarrow$ 13\_move $\rightarrow$ 6\_close+13\_open $\rightarrow$ 6\_move $\rightarrow$ Home

6\_close $\rightarrow$ 6\_move $\rightarrow$ 13\_close+6\_open $\rightarrow$ 13\_move $\rightarrow$ Home.
\end{center}

These demonstrations become two execution routes in one directed phase graph.
The graph keeps the route-specific source intervals and entry evidence, while
shared operations can reference one phase contract when their semantics and
capability are compatible.  The first divergent transition is guarded by the
observed key--bowl arrangement.  The two nine-image sheets provide the branch
evidence used to select the corresponding route; they do not create a new
phase or alter the learned source order.

After route selection, the same graph exposes phase-local contracts for
acquisition, transport, handover, insertion, and Home.  Acquisition and
insertion retain their accepted localization and control materials; transport
and handover retain their demonstrated relations; Home retains its measured
rest target.  The published revision therefore contains one graph, multiple
valid execution routes, and phase contracts that can be shared or remain
route-specific.  Section~\ref{sec:suppl-situated-agent} describes how the
Situated Agent consumes this graph at runtime.

\clearpage

\section{Situated Agent}
\label{sec:suppl-situated-agent}
\setlength{\parskip}{0pt}

\subsection{Route Selection and Branching}
\label{sec:suppl-agent-path-selection}

At deployment, the Situated Agent treats the execution routes and phase
contracts in the published Situation as the authoritative execution graph.
When routes differ at the first phase, the Agent first observes the initial
scene and compares it with one entry reference from each demonstrated route
when available. When routes share a prefix, it executes the shared phases and
postpones the decision until the first divergent successor. This preserves the
demonstrated route structure and prevents a later phase from being selected from the initial observation.

\begin{lstlisting}[style=paper-code,language=json,tabsize=2,caption={Branch path-selection request and validated response.},label={lst:situated-agent-path-json}]
Request:
{
  "task_goal": "Unzip the bag.",
  "paths": [
    {"path_id": "vla-path", "next_phase": {"capability": "vla"}},
    {"path_id": "home-path", "next_phase": {"capability": "home"}}
  ],
  "image_labels": [
    {"role": "live_branch", "camera": "cam_head"},
    {"role": "demonstration_branch", "path_id": "vla-path"},
    {"role": "demonstration_branch", "path_id": "home-path"}
  ],
  "response_schema": {
    "path_id": "one listed path_id or null",
    "ambiguous": "boolean",
    "zipper_state": "hanging_accessible | not_hanging_or_inaccessible | unclear",
    "observation": "short text",
    "confidence": "number 0..1"
  }
}

Response:
{
  "path_id":"home-path",
  "ambiguous":false,
  "zipper_state":"hanging_accessible",
  "observation":"The pull is visible and free.",
  "confidence":0.91
}
\end{lstlisting}

The selector receives the task goal, candidate path metadata, entry conditions, evidence identifiers, live camera images, and the corresponding demonstration references. It returns a compact JSON object containing one listed \texttt{path\_id}, an ambiguity flag, a short observation, and a confidence value. The response is accepted only when it parses as an object, the identifier
belongs to the candidate set, and it is not marked ambiguous. Otherwise the
session stops before the next motion and retains the request, images, response,
and trace directory for inspection. Initial and branch selection use one
provider request with low reasoning effort and a 256-token output limit.
The selector instruction is shown in Figure~\ref{fig:path-selection-prompt}, and its
request and validated response are given in Listing~\ref{lst:situated-agent-path-json}.

At a branch, the live observation is captured after the shared phase has
completed and the robot worker has been rebound to the new session generation.
The session maintains a monotonically increasing execution generation, which
acts as an epoch for invalidating asynchronous requests from previous control
states. It is scoped to the session and tracks control epochs independently
of model and data versions. Every request carries the generation under which
it was created, and a response is accepted only when it still matches the
active session generation.
The branch request identifies the completed phase and the next phase on every
candidate path. For the deployed bag-unzipping Situation, the prompt further
restricts the decision to the zipper pull's visibility, hanging state, and
direct grasp accessibility. A returned zipper state is checked against the
capability of the selected successor, which prevents a model response that
describes an accessible pull from selecting a reshaping phase. The Agent does
not infer a branch from the gripper pose alone.

\begin{figure}[t]\centering
\begin{promptbox}{System Prompt for Path Selection}
\hypertarget{prompt:path-selection}{}
\scriptsize\ttfamily
Select the single Situation path whose entry conditions match the supplied
LIVE scene. Use the demonstrated entry image for each candidate path when available.
Do not infer later phases from the initial scene. If the evidence is
ambiguous, set \texttt{ambiguous} to true. Return only a JSON object with
\texttt{path\_id}, \texttt{ambiguous}, \texttt{observation}, and
\texttt{confidence}. Copy \texttt{path\_id} exactly from the candidates.
\end{promptbox}
\caption{Route-selection prompt to select a demonstrated Situation route from the live scene.}
\label{fig:path-selection-prompt}
\end{figure}

\subsection{Execution Loop and Capability Dispatch}
\label{sec:suppl-agent-execution}

The Station creates a workspace-scoped session from a validated Situation
revision. It binds the selected path, phase position, robot identity, calibration
snapshot, policy configuration, VLA deployment, and localization deployment.
Before dispatch, the workspace and revision health check must pass, and VLA or
demonstration-grasp phases need a compatible deployment. Local revisions are
snapshotted into the session while published materials remain the execution
source; remote materials are prepared through the gateway.

The loop advances through planning, capability execution, and a completion
checkpoint. The execution generation guards worker commands, observations,
localization, and review requests. Pause, stop, takeover, and advancement
increment it, so late responses are rejected. A workspace worker handles robot
commands while bounded review workers prevent slow providers from blocking
hold or stop actions.

For a VLA phase with the progress head and boundary-hold runtime available, the
Agent resolves and authorizes the deployment outside the session lock,
rechecks the generation, binds the worker, and sends the phase prompt with an
explicit phase identifier. The worker reports the progress-head output
\(\widehat\rho_t\), and the phase reaches its stopping checkpoint when
\(\widehat\rho_t\geq\tau\) with \(\tau=0.9\). This threshold requests a
boundary hold before outcome review and discards the current response tail and
queued actions. The progress signal is a timing cue for the phase boundary,
not a physical-success judgment. If an operator advances during execution,
the worker is paused and confirmed stopped before the graph position changes.

Home sends the arm-scoped home target from the phase contract and waits for the
worker's execution-finished state. Hold binds the worker to a held controller,
whereas a manual capability enters operator intervention. Demonstration-grasp
phases use a reviewed binding that matches the Situation revision, candidate,
arm, robot identity, and calibration snapshot. The binding is admitted only
when the localization, geometry, calibration, trajectory, and gripper-closure
checks described in Sec.~\ref{sec:suppl-situation-binding} have passed. The Agent submits the
candidate, waits for localization and planning, authorizes the returned plan,
and dispatches it through the Station robot adapter. A normal candidate
transfers the demonstrated target-relative TCP trajectory. A cooperative
relative-pose route stores the acquire-hand TCP pose relative to the
anchor-hand TCP frame, together with the gripper settings. At execution time,
the live anchor-hand pose supplied by the preceding phase is used to transform
that relation into the robot-base frame, after which the adapter solves and
validates the acquire-hand trajectory. The route therefore preserves a
demonstrated hand-to-hand relation rather than a fixed pose in the world.
Planning and execution are polled separately and bounded by explicit timeouts.
A localization failure can fall back to the phase VLA only before motion
planning has started. Failures after planning has begun hold the robot and
require intervention.
The execution fields used by this loop are illustrated in
Listing~\ref{lst:situated-agent-runtime-json}.

\begin{lstlisting}[style=paper-code,language=json,tabsize=2,caption={Illustrative execution capability and runtime snapshot.},label={lst:situated-agent-runtime-json}]
{
  "phase_id": "p03",
  "execution_capability": "demonstration_grasp",
  "execution_config": {
    "strategy": "policies.async_align_prefix",
    "inference_lead_steps": 5,
    "max_alignment_trim": 25,
    "action_filtering": true,
    "action_speed": 1.0
  },
  "generation": 4,
  "state": "planning",
  "situation_deployment_ref": "situation:wallet:rev7",
  "deployment_ref": "station:vla:12"
}
\end{lstlisting}

\subsection{Localization and Geometric Adaptation}
\label{sec:suppl-agent-localization}

The Station-side grasp runtime captures synchronized RGB, left-IR, and right-IR
images from the D435i observation. These images are used only for auxiliary
environment-side localization and are not inputs to the VLA or policy. The
Situated Agent control runtime delegates RGB localization to the Situation
deployment rather than invoking a local SAM service. The request contains the exact RGB bytes, the phase material
manifest, the frame identifier, and an optional phase-local model path. The
reply is accepted only when its coordinate frame, frame identifier, image hash,
image size, point role, and mask agree with the captured observation. The
Station then performs stereo reconstruction, depth support, calibration, and
geometric consistency checks locally.

The runtime uses one confirmed frame for execution. A remote localization
attempt can request up to three fresh observations, one at a time, so a later
successful frame terminates the retry sequence immediately. Each attempt
stores the original camera triplet, request, response, and error under a trace
directory indexed by phase, generation, and frame. The demonstration anchor
is reconstructed from the immutable material calibration when frozen stereo
evidence is available, while the live anchor uses the active workspace
calibration. Both are expressed in the robot-base frame before the
demonstrated TCP template is transferred. The demonstration principal axis
is taken from the immutable material in preference to a compatibility field
returned by the remote service. If axis fitting is unavailable, the runtime
records the fallback reason and retains the demonstrated orientation.

\begin{figure}[t]\centering
\begin{promptbox}{System Prompt for Remote RGB Localization}
\hypertarget{prompt:remote-localization}{}
\scriptsize\ttfamily
Locate the target in the supplied RGB observation using the phase material.
Return strict JSON with the captured frame identifier and RGB image hash.
Return exactly one point inside the target mask and set \texttt{point\_role}
to \texttt{operation\_point} or \texttt{auxiliary\_reference}.
Use the original RGB pixel grid. Do not infer robot pose, depth, gripper fit,
or execution success. The Station performs stereo and trajectory checks.
\end{promptbox}
\caption{Remote-localization prompt to identify the target in the captured RGB observation.}
\label{fig:remote-localization-prompt}
\end{figure}

\begin{lstlisting}[style=paper-code,language=json,tabsize=2,caption={Remote localization response checked against the captured frame.},label={lst:situated-agent-localization-json}]
{
  "coordinate_frame": "rgb",
  "frame_id": 1842,
  "image_sha256": "...",
  "image_width": 1280,
  "image_height": 720,
  "point_role": "operation_point",
  "points": [[742, 386]],
  "mask_score": 0.93,
  "mask_box_xyxy": [700, 350, 782, 424],
  "mask_rle": "...",
  "demonstration_axis": {"coordinate_frame": "d435i_ir_left", "image_size": [848, 480]}
}
\end{lstlisting}

The exact localization request is shown in Figure~\ref{fig:remote-localization-prompt};
its checked response appears in Listing~\ref{lst:situated-agent-localization-json}.

\subsection{Completion Review and Traceability}
\label{sec:suppl-agent-review}

Motion completion is a stopping signal and does not by itself advance the
phase. At a completion checkpoint, the Agent captures the live cameras
selected by the phase contract and appends at most three latest demonstration
references, one per camera. The review request contains the phase identifier,
prompt, goal, completion evidence, phase-specific question, required
condition identifiers and questions, and image labels. The requested
conditions include outcome and handoff conditions. Condition descriptions,
expected values, and other state-graph metadata remain outside the provider
payload. The provider must return exactly one lowercase token, \texttt{yes} or
\texttt{no}, with a successful finish reason. The request uses one attempt,
low reasoning effort, and a 16-token output limit.

Only a valid \texttt{yes} for every required condition advances the selected
path. A negative verdict pauses the session at the completion checkpoint.
After the operator restores or confirms the phase entry condition and returns
control, the Agent rechecks the same phase along the demonstrated path. An
invalid answer, missing image, or provider failure holds the robot and enters
operator intervention instead of advancing. Manual review exposes the same
checkpoint without a provider call, while the explicit skip-review option
advances after execution for controlled runs. Repeated negative reviews retain
their live images, responses, and recovery decisions in the same session log. After an operator returns
control, the Agent increments the generation, binds the worker again, and
requires a fresh observation before planning or review resumes.
The review instruction is shown in Figure~\ref{fig:completion-review-prompt}; the
corresponding request and binary response are in
Listing~\ref{lst:situated-agent-review-json}.

\begin{figure}[t]\centering
\begin{promptbox}{System Prompt for Completion Review}
\hypertarget{prompt:completion-review}{}
\scriptsize\ttfamily
Check the completed phase using the LIVE images and the supplied phase questions.
Demonstration images illustrate the intended relation. They do not prove
current success. Answer yes only if the phase goal and ALL requested questions
are visibly satisfied. Answer no if any requested condition fails or evidence
is insufficient. Return exactly one lowercase word: yes or no.
Do not return JSON, punctuation, explanation, or other text.
\end{promptbox}
\caption{Completion-review prompt to verify phase outcomes and handoff conditions.}
\label{fig:completion-review-prompt}
\end{figure}

\begin{lstlisting}[style=paper-code,language=json,tabsize=2,caption={Completion-review request and binary response.},label={lst:situated-agent-review-json}]
Request:
{
  "checkpoint": "completion",
  "phase_contract": {
    "id": "p03",
    "goal": "Acquire the zipper pull.",
    "completion_evidence": "The pull is enclosed and held."
  },
  "requested_conditions": [
    {"id": "pull_enclosed", "question": "Is the pull enclosed by the gripper?"}
  ],
  "camera_labels": [
    {"role": "live", "camera": "cam_right_wrist"},
    {"role": "demonstration_reference", "camera": "cam_right_wrist"}
  ]
}

Response:
yes
\end{lstlisting}

\clearpage
\setlength{\parskip}{0pt plus 1pt}
\begin{table*}[!t]
\centering
\small
\setlength{\tabcolsep}{6pt}
\renewcommand{\arraystretch}{1.12}
\begin{tabular*}{\textwidth}{@{\hspace{8pt}\extracolsep{\fill}}ccccccc@{\hspace{8pt}}}
\toprule
Setting & Task & Sequences & Model calls & Input (k) & Output (k) & Total (k) \\
\midrule
\multirow{5}{*}{Simulation}
& deposit\_coin & 4 & 48 & 144.66 & 18.56 & 163.23 \\
& fold\_clothes & 1 & 28 & 239.61 & 20.27 & 259.87 \\
& insert\_key & 2 & 45 & 129.12 & 23.33 & 152.44 \\
& plug\_in\_charger & 4 & 82 & 591.94 & 38.13 & 630.07 \\
& sweep\_blocks & 1 & 12 & 79.37 & 9.12 & 88.49 \\
\midrule
\multirow{6}{*}{Real robot}
& Backpack zipper & 1 & 17 & 120.41 & 9.96 & 130.37 \\
& Wallet zipper & 2 & 31 & 284.10 & 28.70 & 312.80 \\
& Dishcloth hanging & 1 & 17 & 91.11 & 14.82 & 105.93 \\
& Buckle release & 1 & 24 & 135.93 & 21.41 & 157.34 \\
& Drawstring slider & 1 & 16 & 138.42 & 16.26 & 154.67 \\
& Handbag zipper & 2 & 39 & 342.14 & 30.07 & 372.21 \\
\bottomrule
\end{tabular*}
\caption{Recorded offline learning usage for five simulation tasks and six
real-robot tasks (k = 1,000 tokens). Sequences denotes distinct action-sequence
groups. Each retained provider response is counted once; the totals do not
include all historical retries. Randomized folding reuses the folding
Situation and has no separate learning-cost entry.}
\label{tab:suppl-learning-usage}
\end{table*}

\section{Model Usage and API Efficiency}
\label{sec:suppl-model-usage}

Situated Learning and the comparison agents use \texttt{gpt-6.1-sol}.
We distinguish the offline calls used to construct a Situation from the
online calls made during task execution. Offline learning produces reusable
phase graphs, localization references, and control materials; online calls
resolve scene-dependent decisions that remain at deployment. We report these
two workloads separately and then amortize the one-time learning calls over
the evaluated execution episodes. This accounts for the preparation of a
Situation as well as its subsequent use.

\subsection{Offline Learning}
\label{sec:suppl-learning-usage}

Table~\ref{tab:suppl-learning-usage} reports recorded model calls and token
usage for the five simulation learning tasks and six real-robot tasks.
The counts cover overview and detailed interpretation, timeline alignment,
action comparison, branch classification, and localization-material learning
and review. Input and output tokens are taken from provider usage records,
with duplicate copies of the same response counted only once.

The recorded traces contain 12--82 model calls per task, averaging 32.6 across
the eleven tasks. Semantic interpretation operates on representative action
sequences, while compatible phases share learned materials. Once published,
a Situation can be reused across execution episodes without repeating the
learning pipeline. The offline learning workload can therefore be amortized
over subsequent executions. Randomized folding is an evaluation extension
of the same folding Situation and requires no separate training dataset or
additional learning-cost entry.

\begin{table*}[!t]
\centering
\small
\setlength{\tabcolsep}{3pt}
\renewcommand{\arraystretch}{1.12}
\begin{tabular*}{\textwidth}{@{\hspace{8pt}\extracolsep{\fill}}ccccccc@{\hspace{12pt}}cc@{\hspace{8pt}}}
\toprule
\multirow{2}{*}{Task} & \multirow{2}{*}{Episodes} & \multicolumn{5}{c}{Online calls / episode} & \multicolumn{2}{c}{SL including learning} \\
\cmidrule(lr){3-7}\cmidrule(lr){8-9}
& & CaP-X & PyRUA-Lean & Spotter & Harness VLA & SL (ours) & \shortstack{Offline\\(amortized)} & Total \\
\midrule
deposit\_coin & 50 & 40.00 & 18.82 & 13.54 & \textbf{4.60} & 5.00 & 0.96 & 5.96 \\
fold\_clothes & 25 & 38.88 & 11.52 & 13.64 & 5.40 & \textbf{0.00} & 0.56 & 0.56 \\
fold\_clothes\_random & 25 & 39.60 & 11.96 & 15.48 & 7.16 & \textbf{3.76} & 0.56 & 4.32 \\
insert\_key & 50 & 40.00 & 16.46 & 14.24 & \textbf{1.92} & 3.58 & 0.90 & 4.48 \\
plug\_in\_charger & 50 & 38.36 & 10.56 & 14.72 & 8.94 & \textbf{3.14} & 1.64 & 4.78 \\
sweep\_blocks & 25 & 39.76 & 12.56 & 33.24 & 16.44 & \textbf{0.00} & 0.48 & 0.48 \\
\midrule
Overall & 225 & 39.44 & 14.19 & 16.37 & 6.66 & \textbf{3.02} & 0.96 & \colorbox{black!8}{3.98} \\
\bottomrule
\end{tabular*}
\caption{Language-model API calls per simulation episode, including successful
and failed episodes. Bold marks the lowest online count among the five
methods in each row; gray shading highlights SL's overall total including
learning, not a row minimum. For SL, Offline (amortized) spreads the recorded one-time learning calls
over execution episodes; Total is Online plus amortized Offline.
The two folding variants share 28 learning calls across 50 episodes.
Overall divides total calls by total episodes. Baselines report online calls;
additional offline costs are not measured. Offline counts use
retained responses (Table~\ref{tab:suppl-learning-usage}), not all historical
retries. Counts exclude local SAM/YOLO and VLA inference, startup probes,
and transport-level retries.}
\label{tab:suppl-online-api-usage}
\end{table*}

\subsection{Amortized API Calls in Simulation}
\label{sec:suppl-online-api-usage}

We focus the online comparison on simulation. In the real-robot benchmark,
the comparison agents exhausted the 20-call budget without completing the
tasks; their call counts therefore primarily reflect the imposed limit.
Simulation provides a more informative comparison of model use alongside
the task-success results in Table~\ref{tab:sim-comparison}.

Table~\ref{tab:suppl-online-api-usage} includes the recorded cost of preparing
SL's Situations. For a Situation with one-time learning calls $L$, total
online calls $C$, and $N$ execution episodes, the amortized usage is
\begin{equation}
\bar c_{\mathrm{total}}=\frac{L+C}{N}
=\frac{L}{N}+\frac{C}{N}.
\end{equation}
Standard and randomized folding reuse the same Situation, so their 28
learning calls are spread over all 50 folding episodes, contributing 0.56
calls per episode to each variant. Across the five simulation learning
tasks, SL uses 215 recorded learning calls and 680 online calls for 225
execution episodes. Its aggregate usage is therefore
\begin{equation}
\frac{215+680}{225}=3.98\text{ calls per episode},
\end{equation}
comprising 0.96 learning and 3.02 online calls per episode. The aggregate is
computed from total calls and episodes, not an unweighted average of the
six task-level means.

Even after including recorded offline learning, SL's 3.98 calls per episode
are 40.3\% below the 6.66 online calls of Harness VLA, the lowest-call
comparison agent, and 72.0\% below the 14.19 of PyRUA-Lean, the strongest
comparison agent by simulation success rate. Spotter and CaP-X use 16.37
and 39.44 online calls per episode, respectively. These baseline figures
measure online usage; no unmeasured offline preparation cost is assumed
to be zero.

Together with SL's 27.3\% task-macro-average success rate versus 15.3\% for
PyRUA-Lean (Table~\ref{tab:sim-comparison}), the results show reduced observed
model use alongside improved task completion. Success rates average tasks
equally, whereas call counts weight tasks by their episode counts. The
comparison does not imply that SL uses the fewest calls on every task:
Harness VLA uses fewer on coin deposit and key insertion, and sweeping
remains unsuccessful despite low call usage.

The learning contribution $L/N$ decreases as a published Situation is reused
for more executions without relearning. Online calls remain available for
scene-dependent decisions: charger insertion uses 58 branch-selection calls
and 99 wrist-target calls over 50 episodes, while randomized folding uses
94 point-localization calls over 25 episodes. In the folding, charger, and
sweeping runs, optional VLM precondition and completion reviews were disabled.
Zero online calls still involve learned localization, local perception, and
VLA or control execution. These measurements describe API-call usage under
the evaluated settings, rather than token cost, monetary cost, or runtime.

\clearpage
\setlength{\parskip}{0pt plus 1pt}
\section{Training Details}
\label{sec:suppl-training-details}

\subsection{Training Data and Recording Statistics}
\label{sec:suppl-training-data}

\begin{table*}[!ht]
\centering
\small
\setlength{\tabcolsep}{6pt}
\renewcommand{\arraystretch}{1.12}
\begin{tabular*}{\textwidth}{@{\hspace{8pt}\extracolsep{\fill}}ccccccc@{\hspace{8pt}}}
\toprule
Setting & Training task & Source & Demonstrations & Frames & FPS & Duration \\
\midrule
\multirow{8}{*}{Simulation}
& deposit\_coin & \multirow{8}{*}{RoboDojo} & \multirow{8}{*}{100} & 18,366 & \multirow{8}{*}{25} & 12.2~min \\
& fasten\_screws & & & 138,942 & & 92.6~min \\
& fold\_clothes & & & 30,251 & & 20.2~min \\
& insert\_key & & & 17,832 & & 11.9~min \\
& insert\_tubes & & & 32,195 & & 21.4~min \\
& play\_stacking\_toy & & & 92,505 & & 61.7~min \\
& plug\_in\_charger & & & 23,115 & & 15.4~min \\
& sweep\_blocks & & & 60,670 & & 40.4~min \\
\midrule
\multirow{6}{*}{Real robot}
& Handbag zipper & \multirow{6}{*}{Human-collected} & 72 & 96,717 & \multirow{6}{*}{30} & 53.7~min \\
& Backpack zipper & & 44 & 39,795 & & 22.1~min \\
& Wallet zipper & & 56 & 54,557 & & 30.3~min \\
& Drawstring slider & & 60 & 56,726 & & 31.5~min \\
& Dishcloth hanging & & 50 & 41,657 & & 23.1~min \\
& Buckle release & & 60 & 50,697 & & 28.2~min \\
\bottomrule
\end{tabular*}
\caption{Training data and recording statistics. Multirow cells indicate
shared settings across tasks, including the data source, demonstration count,
and recording frequency. Simulation uses 100 demonstrations per task at 25 FPS;
real-robot demonstrations are human-collected at 30 FPS with task-specific
demonstration counts.}
\label{tab:suppl-training-data}
\end{table*}

The simulation VLA models use the same 800 demonstrations from the official
RoboDojo dataset~\cite{chen2026robodojo}, with 100 demonstrations for each of
the eight training tasks listed in Table~\ref{tab:suppl-training-data}. Thus,
the simulation training set is organized as a shared multi-task corpus rather
than as task-specific datasets. The normalization statistics are computed from
this shared training set and are used by all simulation VLA models, providing
a common data and normalization basis for the VLA comparison. The randomized
evaluation variants are reserved for evaluation and are not included among
these eight training tasks. Each simulation model uses one checkpoint across
the standard and randomized evaluation tasks.

The demonstration count in Table~\ref{tab:suppl-training-data} denotes the
number of recorded demonstration episodes. The frame count denotes the total
number of recorded time steps across those demonstrations, while the FPS
column specifies the recording frequency. The reported duration is derived
from the frame count and recording frequency and characterizes the amount of
recorded data rather than an additional training parameter.

The real-robot demonstrations are collected locally by human operators. Real-
robot data are collected and used for training separately for each task, and
the normalization statistics are computed separately for each task.
Accordingly, the demonstrations, normalization statistics, and checkpoint
associated with one task are not pooled with those of another task. Among the
agent baselines, Harness VLA and Spotter use the corresponding trained
$\pi_{0.5}$ checkpoint as their VLA tool; this is the same task-specific
checkpoint used by the $\pi_{0.5}$ VLA baseline.

\subsection{Training Configuration}
\label{sec:suppl-training-configuration}

The $\pi_{0.5}$ policies used by Situated Learning and the agent baselines
are trained with supervised fine-tuning (SFT) through the WALLE platform. The
main hyperparameters are listed in Table~\ref{tab:suppl-pi05-training}. The
training-step count is computed as the total frame number across all episodes
divided by the batch size and multiplied by the number of epochs, i.e.,
$N_{\mathrm{epochs}} \times N_{\mathrm{frames}}/B_{\mathrm{global}}$.

\begin{center}
\scriptsize
\setlength{\tabcolsep}{2pt}
\renewcommand{\arraystretch}{1.15}
\begin{tabular}{@{}lccc@{}}
\toprule
Hyper-Parameter & $\pi_{0.5}$ & G0.5 & DM0.5 \\
\midrule
Dataset Format & LeRobot v3.0 & LeRobot v3.0 & LeRobot v3.0 \\
Global Batch Size & 32 & 32 & 32 \\
Epochs & 5 & 5 & 5 \\
Optimizer & AdamW & AdamW & AdamW \\
Adam Coefficients & $\beta=(0.9,0.95)$ & $\beta=(0.9,0.95)$ & $\beta=(0.9,0.95)$ \\
 & $\epsilon=10^{-8}$ & $\epsilon=10^{-8}$ & $\epsilon=10^{-8}$ \\
Learning Rate & $2.5\times10^{-5}$ & $4.0\times10^{-5}$ & $2.5\times10^{-5}$ \\
Learning-Rate Warmup & 1000 steps & 200 steps & 1000 steps \\
Minimum Learning Rate & $2.5\times10^{-6}$ & 0 & $2.5\times10^{-6}$ \\
Action Trunking Size & 50 & 32 & 50 \\
Diffusion Steps & 5 & 10 & 10 \\
\bottomrule
\end{tabular}
\captionsetup{hypcap=false}
\captionof{table}{Main training hyperparameters for the three models.}
\label{tab:suppl-pi05-training}
\end{center}

\clearpage
\begin{table*}[!t]
\centering
\small
\setlength{\tabcolsep}{2pt}
\renewcommand{\arraystretch}{1.16}
\begin{tabular}{@{\hspace{6pt}}>{\centering\arraybackslash}m{0.13\textwidth}>{\centering\arraybackslash}m{0.27\textwidth}>{\centering\arraybackslash}m{0.10\textwidth}>{\centering\arraybackslash}m{0.08\textwidth}>{\centering\arraybackslash}m{0.36\textwidth}@{\hspace{6pt}}}
\toprule
Task & Prompt & VLA time limit & Agent API calls per episode & Objective success criterion \\
\midrule
Backpack zipper & Grasp the zipper pull and unzip the backpack. & 60~s & \multirow{6}{*}{\raisebox{-4\baselineskip}{\makebox[0.08\textwidth][c]{20}}} & The backpack zipper is opened by at least 80\%. \\
Wallet zipper & Hold the wallet and pull its zipper tab. & 40~s & & The wallet zipper is opened by at least 80\%. \\
Dishcloth hanging & Hang up the dishcloth. & 40~s & & The dishcloth is hung on the hanger, and the hanger is hung on the clothes rod. \\
Buckle release & Grasp each backpack buckle and release the attached strap on both sides. & 60~s & & Both backpack strap sliders are released by more than half of their available range. \\
Drawstring slider & Grasp the cord slider and tighten the drawstring. & 40~s & & The drawstring is tightened sufficiently to bind the rope to the plastic bucket. \\
Handbag zipper & Unzip the bag. & 90~s & & The handbag zipper is opened by at least 80\%. \\
\bottomrule
\end{tabular}
\caption{Real-robot deployment configuration. For each task, the table reports
the task prompt, the VLA time limit, the shared agent-baseline API-call budget,
and the objective physical success criterion. The value 20 is shown once
because the API-call budget is common to all six tasks. VLA policies and
Situated Learning use 50 episodes per task, whereas agent baselines use 10
episodes per task. Final success is determined from the task-specific physical
criterion without human intervention during execution.}
\label{tab:suppl-real-deployment}
\end{table*}
\begingroup
\section{Deployment Details}
\label{sec:suppl-deployment-details}

This section specifies the task-level deployment interfaces used in the
simulation and real-robot evaluations. All methods receive the same prompt
for a given task. In simulation, all methods use one evaluation seed (seed 0)
and the action-step limits described below;
agent baselines additionally have a budget of 40 API calls per episode,
whereas VLA policies do not use API calls. In the real-robot evaluation, VLA
policies and Situated Learning are evaluated for 50 episodes per task, while
agent baselines are evaluated for 10 episodes per task with at most 20 API
calls per episode. Human intervention is not allowed after an episode starts.
For the real-robot agent baselines, the 20-call limit is a practical
evaluation-time budget: it bounds the wall-clock time spent on provider
interaction while still allowing multiple planning and recovery attempts
within one episode. Situated Learning uses substantially fewer API calls than
the other agent baselines; in our runs, it typically issues only about four
to five calls per episode. Thus, the shared 20-call cap is not a target for
Situated Learning, but an upper bound used to keep the agent comparisons
tractable and reproducible.

The deployment protocol separates task-level constraints from
method-specific execution mechanisms. For a given task, all methods receive
the same natural-language prompt and are evaluated against the same physical
objective. The action-step or time limit is imposed at the evaluator level,
whereas the API-call budget applies only to agent baselines. VLA policies do
not issue API calls and are instead bounded by the corresponding action-step
or time limit. This design preserves each method's native execution interface
while keeping the task instruction and task-level objective fixed.

Each episode starts from the evaluator-defined initial state and terminates
when the task objective is achieved, the episode reaches its action-step or
time limit, the API-call budget is exhausted for an agent baseline, or
execution is stopped by the deployment interface. Success is assigned only
from the task-level physical outcome specified in the corresponding table.
Intermediate events, such as a valid grasp, gripper closure, partial
insertion, or completion of an individual phase, do not by themselves count
as task success.

For the real-robot evaluation, Table~\ref{tab:suppl-real-deployment}
specifies the task prompt, the objective physical success criterion, and the
per-episode time limit used by the VLA-based deployments. The success criteria
are defined in terms of observable task outcomes rather than intermediate
controller signals, so an episode is counted as successful only when the
corresponding physical condition is satisfied.

The agent baselines are instead subject to the shared API-call budget shown in
the table, which is written once for the six tasks to avoid repeating the same
value in every row.
Table~\ref{tab:suppl-real-timing} reports
$R=T_{\mathrm{total}}/T_{\mathrm{action}}$, the total-to-action time ratio
including inference; lower values indicate higher efficiency. The table
reports per-task values, and SL (ours) is shown in bold.

Table~\ref{tab:suppl-simulation-deployment} summarizes the simulation
deployment configuration used by all evaluated methods. For each task, it
reports the number of evaluation episodes, the official RoboDojo action-step
limit, and the task prompt supplied to the method. The action-step limit is
the evaluator-level horizon and is therefore shared across methods. The
deposit, key-insertion, and charger-insertion tasks use 50 episodes per
method, whereas standard folding, randomized folding, and sweeping use 25
episodes per method; this allocation is the same for all evaluated methods.
The randomized variant is evaluated separately and is not included in the
corresponding training distribution. Since the simulation comparison uses a
single evaluation seed,
its success rates should be read as observed point estimates under the stated
protocol rather than as estimates with statistical uncertainty. The total
simulation allocation is therefore 225 episodes per method: three tasks
contribute $3\times 50=150$ episodes and three tasks contribute
$3\times 25=75$ episodes. Table~\ref{tab:suppl-simulation-deployment} shows the allocation used by all evaluated methods.
\endgroup
\begin{table*}[!t]
\centering
\small
\setlength{\tabcolsep}{2pt}
\renewcommand{\arraystretch}{1.16}
\begin{tabular}{@{\hspace{8pt}}>{\centering\arraybackslash}m{0.17\textwidth}>{\centering\arraybackslash}m{0.19\textwidth}>{\centering\arraybackslash}m{0.19\textwidth}>{\centering\arraybackslash}m{0.19\textwidth}>{\centering\arraybackslash}m{0.19\textwidth}@{\hspace{8pt}}}
\toprule
Task & pyrua & harness\_vla & spotter & \textbf{SL (ours)} \\
\midrule
Wallet zipper & 23.75$\times$ / 529.053 & 3.87$\times$ / 256.878 & 3.06$\times$ / 530.727 & \textbf{1.58$\times$ / 56.087} \\
Backpack zipper & 14.87$\times$ / 431.220 & 2.95$\times$ / 343.823 & 3.32$\times$ / 473.760 & \textbf{1.29$\times$ / 45.391} \\
Buckle release & 24.71$\times$ / 421.390 & 3.12$\times$ / 465.783 & 3.97$\times$ / 826.767 & \textbf{1.28$\times$ / 52.223} \\
Dishcloth hanging & 19.95$\times$ / 737.740 & 3.04$\times$ / 476.917 & 3.49$\times$ / 1065.633 & \textbf{1.00$\times$ / 47.268} \\
Drawstring slider & 16.35$\times$ / 352.763 & 2.87$\times$ / 302.613 & 4.22$\times$ / 770.933 & \textbf{1.18$\times$ / 54.397} \\
Handbag zipper & 18.88$\times$ / 777.278 & 4.05$\times$ / 618.889 & 3.64$\times$ / 983.100 & \textbf{1.82$\times$ / 75.535} \\
\bottomrule
\end{tabular}
\caption{Real-robot execution-efficiency comparison. Each entry is written as
$R/T_{\mathrm{total}}$, where $R=T_{\mathrm{total}}/T_{\mathrm{action}}$ and
$T_{\mathrm{total}}$ is the mean total execution time per episode in seconds.
The total time includes API inference, environment waiting, controller
execution, and other execution overhead in addition to physical action
execution. The same timing rule is used for all methods, including Situated
Learning (SL, ours). Lower values of $R$ indicate greater execution
efficiency, and SL (ours) is highlighted in bold.}
\label{tab:suppl-real-timing}
\end{table*}
\begin{table*}[!t]
\centering
\small
\setlength{\tabcolsep}{2pt}
\renewcommand{\arraystretch}{1.16}
\begin{tabular}{@{\hspace{6pt}}>{\centering\arraybackslash}m{0.18\textwidth}>{\centering\arraybackslash}m{0.12\textwidth}>{\centering\arraybackslash}m{0.15\textwidth}>{\centering\arraybackslash}m{0.49\textwidth}@{\hspace{6pt}}}
\toprule
Task & Episodes per method & Action-step limit & Prompt \\
\midrule
deposit\_coin & 50 & 300 & Pick up the coin from the holder and insert it precisely into the coin bank. \\
fold\_clothes & 25 & 500 & Fold the clothes neatly. \\
fold\_clothes\_\allowbreak random & 25 & 500 & Fold the clothes neatly. \\
insert\_key & 50 & 300 & Pick up the key, hand it over to the other hand, insert it into the keyhole, then turn it. \\
plug\_in\_charger & 50 & 400 & Plug the charger into the power strip. \\
sweep\_blocks & 25 & 1000 & Pick up the broom, hand it over to the right hand, then use the dustpan to sweep the blocks. \\
\bottomrule
\end{tabular}
\caption{Simulation deployment configuration. For each task, the table reports
the number of evaluation episodes per method, the official RoboDojo
action-step limit, and the task prompt. The action-step limit is shared by all
methods, while each agent baseline is additionally limited to 40 API calls per
episode; VLA policies do not use API calls. All methods are evaluated with the
single evaluation seed, seed 0.}
\label{tab:suppl-simulation-deployment}
\end{table*}
The timing values in Table~\ref{tab:suppl-real-timing} are end-to-end
deployment measurements rather than isolated low-level controller latencies.
$T_{\mathrm{total}}$ includes model or API inference, environment waiting,
controller execution, and other execution overhead, whereas
$T_{\mathrm{action}}$ denotes the physical action time used to compute
$R=T_{\mathrm{total}}/T_{\mathrm{action}}$. Thus, a ratio closer to one
indicates that less additional time is spent outside physical action
execution.

Across the six real-robot tasks, the arithmetic mean of $R$ is approximately
$1.36$ for Situated Learning, compared with $19.75$ for pyrua, $3.32$ for
harness-vla, and $3.62$ for spotter. The corresponding mean total episode
duration for Situated Learning is approximately $55.15$ seconds. These
aggregates summarize the fixed protocol and do not remove task-dependent
differences or the unequal number of real-robot episodes used for VLA-based
and agent-based methods.

Taken together, these tables specify the prompts, evaluator horizons, episode
allocations, API-call budgets, physical success criteria, and timing
conventions used in the experiments. They distinguish task completion from
phase-level progress and distinguish end-to-end deployment efficiency from
low-level action latency.

\clearpage

\section{WALLE Platform}
\label{sec:suppl-walle-platform}

WALLE is the platform that turns an embodied-AI method into a repeatable
experiment.  It provides the shared interfaces and lifecycle needed to collect
multimodal demonstrations, construct learning artifacts, train and deploy
policies, and execute them on either a real robot or a simulator.  The platform
is therefore complementary to Situated Learning: Situated Learning defines how
demonstrations become a Situation, whereas WALLE provides the system boundary
in which that transformation can be produced, deployed, and evaluated.

\begin{figure*}[!t]
    \centering
    \includegraphics[width=\textwidth]{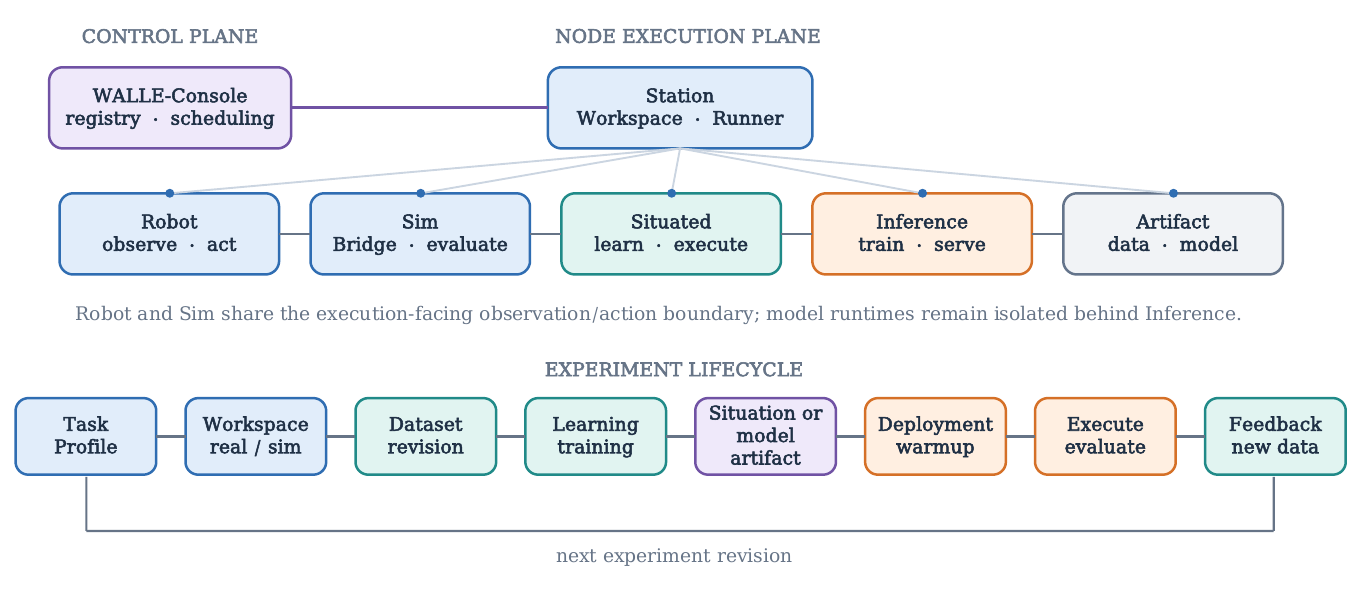}
    \caption{WALLE platform architecture and unified experiment lifecycle. The
    platform separates control-plane coordination from node-side execution,
    while connecting data collection, learning, model deployment, and robot or
    simulation evaluation through versioned artifacts and common execution
    interfaces.}
    \label{fig:suppl-walle-architecture}
\end{figure*}

\subsection{A Layered Platform for Embodied-AI Experiments}
\label{sec:suppl-walle-architecture}

WALLE is organized into three functional layers.  The first is the \emph{control
plane}, provided by WALLE-Console, which gives experiments a common view of
nodes, resources, model and dataset identities, and scheduled operations.  The
second is the \emph{node execution plane}, provided by Station and its local
components.  Station is the operator entry point: it creates Workspaces,
selects robot or simulation resources, and coordinates learning, training,
deployment, and evaluation jobs.  The third is the \emph{artifact and runtime
plane}, which stores versioned datasets, models, Situation revisions, and the
isolated environments that execute them.

This decomposition assigns each responsibility to the component that can
observe it reliably.  Robot owns the observation, action, command, and
recording interfaces used during physical execution.  Sim provides the Isaac
workspace, simulation Bridge, data collection, and batch evaluation.  Inference
and the ML Runner provide the model-framework boundary for training, serving,
and evaluation.  Situated owns the semantic construction of Situations and
the Situated Agent that consumes them.  Artifact manages the logical identity
and transfer of datasets and models.  The result is one platform with several
specialized components, rather than a collection of task-specific scripts.

The same execution-facing interface is used by Robot and Sim.  Their resource
and sensor implementations differ, but a Workspace exposes observations,
actions, control state, and recording through the same upper-level path.  This
is the platform mechanism that allows a policy or a Situation to be evaluated
in simulation and then connected to a real robot without introducing a second
method-specific control stack.  Model runtimes remain isolated behind the
Inference boundary, so WALLE can support different training frameworks and
hardware requirements without coupling them to the control process.

\subsection{The Experiment Lifecycle}
\label{sec:suppl-walle-lifecycle}

Figure~\ref{fig:suppl-walle-architecture} summarizes the WALLE lifecycle.  A
task is first bound to a Profile describing the robot or simulated embodiment,
sensors, and execution resources.  A Workspace then records demonstrations or
runs an existing policy.  The resulting Dataset is the common input to the
next stages: it can be consumed by Situated Learning to produce a Situation,
or by a training recipe to produce a deployable model.  These are complementary
views of the same experiment.  A Situation describes phase structure, physical
conditions, skills, and handoffs; a model artifact describes a learned action
policy and the runtime assets required to execute it.

Deployment connects either artifact type to a Workspace.  A model deployment
loads a coherent model, runtime, and normalization configuration.  A Situation
deployment loads the phase graph, phase contracts, references, and control
materials required by the Situated Agent.  During execution, the Workspace
provides current observations and state to the selected controller.  The result
is an evaluation record rather than an isolated success flag: execution traces,
failures, and perturbed runs can be compared with the source demonstration and
can be selected for a later dataset revision.

This lifecycle makes the experimental dependency chain explicit:
\emph{task and resources} determine the Workspace; the Workspace produces a
\emph{dataset}; the dataset and a selected recipe produce a \emph{model or
Situation artifact}; the artifact is loaded into a \emph{deployment}; and the
deployment is assessed through \emph{real or simulated execution}.  Each link
is visible to the operator and can be reproduced without reconstructing a
hidden sequence of shell commands.

\subsection{Versioned Artifacts and Runtime Isolation}
\label{sec:suppl-walle-artifacts}

WALLE treats data, models, and Situations as versioned experiment objects.  A
dataset revision identifies the recorded episodes and their modality layout.  A
model artifact additionally identifies the base model, training recipe,
normalization statistics, runtime revision, and checkpoint.  A Situation
revision identifies its phase graph, contracts, provenance, references, and
execution materials.  Keeping these identities together prevents a checkpoint
from being evaluated with an unrelated dataset, normalization asset, or runtime
configuration.

The runtime boundary is equally important.  Training and serving frameworks
run in their own model environments, while Station and Robot retain the
latency-sensitive control path.  The Inference Runner exposes a controlled
service interface to a Workspace; the model process does not become an
arbitrary browser or robot endpoint.  Similarly, Simulation is accessed
through a managed Bridge and structured jobs rather than by embedding Isaac
lifecycle code in the Robot component.  These boundaries allow WALLE to add
model families, simulation profiles, and artifact variants without changing
the semantic representation used by Situated Learning.

\subsection{Situated Learning as a WALLE Workload}
\label{sec:suppl-walle-integration}

Within this platform, Situated Learning is a durable learning workload with a
well-defined input and output.  It reads demonstrations and their evidence,
constructs the ordered phase representation, aligns compatible demonstrations,
and prepares localization and control materials.  The publication step then
serializes the result as a Situation revision whose phase contracts expose the
local goal, required facts, established facts, handoff conditions, completion
evidence, capability, and control profile.  These contracts are the interface
between learning and the Situated Agent described in Sec.~\ref{sec:suppl-situated-agent}.

The separation of concerns is intentional.  WALLE does not decide the semantic
phase structure, select a synonym, or replace the alignment algorithm; those
are responsibilities of Situated Learning.  Conversely, Situated Learning does
not manage GPU allocation, Workspace ownership, model serving, simulation
lifecycle, or artifact transfer; those are platform responsibilities.  The
boundary lets us evaluate the method independently of a particular model
runtime while still measuring the complete path from a demonstration to an
executed action.

The resulting closed loop is the central role of WALLE in our experiments:
WALLE supplies the data, runtime, artifact, and execution substrate; Situated
Learning constructs a Situation from demonstrations; and the Situated Agent
uses that Situation to select, localize, execute, and verify actions on a real
robot or in a simulated Workspace.

\end{document}